\pdfoutput=1
\documentclass{article}

 \usepackage[dblblindworkshop, final]{neurips_2026}

\usepackage[utf8]{inputenc}
\usepackage[T1]{fontenc}
\usepackage{hyperref}
\usepackage{url}
\usepackage{booktabs}
\usepackage{amsfonts}
\usepackage{amsmath}
\usepackage{amssymb}
\usepackage{nicefrac}
\usepackage{microtype}
\usepackage{xcolor}
\usepackage{graphicx}
\usepackage{multirow}
\usepackage{array}
\usepackage{float}
\usepackage{soul}

\graphicspath{{neurips_figures/}}
\newcolumntype{P}[1]{>{\raggedright\arraybackslash}p{#1}}
\newcommand{\code}[1]{\texttt{#1}}
\DeclareMathOperator*{\argmax}{arg\,max}
\workshoptitle{PTA: From Pretrained Representations to Acting Agents}

\usepackage[utf8]{inputenc}
\usepackage[T1]{fontenc}
\usepackage{hyperref}
\usepackage{url}
\usepackage{booktabs}
\usepackage{amsfonts}
\usepackage{nicefrac}
\usepackage{microtype}
\usepackage{xcolor}

\title{Non-Stationary Multi-Armed Bandit Algorithms with Time Series Foundation Models}

\author{%
  Sofia~Gilardini\\
  University of Oxford\\
  \texttt{sofia.gilardini@stats.ox.ac.uk} \\
  \And
  Kelly W. Zhang \\
  Imperial College London \\
  \texttt{kelly.zhang@imperial.ac.uk} \\
}

\begin{document}

\maketitle

\begin{abstract}
Non-stationary bandit algorithms commonly require hyperparameters that encode the structure or rate of environmental change, and their empirical performance can be highly sensitive to these choices. Setting such hyperparameters typically requires either sufficient historical data or prior knowledge of the environment, both of which are often unavailable in practice. We investigate whether pretrained time series foundation models can enable robust decision-making across diverse non-stationary bandit environments without environment-specific hyperparameters. A central challenge is that time series foundation models are generally trained with complete time series, whereas bandit policies must select actions to maximize cumulative reward under partial, action-dependent feedback. We use pretrained time series foundation models to forecast each arm’s next-step reward and act on the forecasts with a simple epsilon-greedy decision rule. Across environments constructed from synthetic processes and real-world time series datasets, we find that these simple policies can match or outperform a range of non-stationary bandit baselines when environment-specific tuning is not possible. 

\end{abstract}

\vspace{-8pt}

\section{Introduction}
\label{sec:intro}

\vspace{-5pt}

In a non-stationary multi-armed bandit (MAB) the learner chooses repeatedly among a number of arms whose mean rewards drift. Non-stationary MAB algorithms commonly have hyperparameters related to the rate or structure of the environment's variation. Setting these hyperparameters poorly can significantly degrade the empirical performance of these algorithms in practice. Effective hyperparameter selection typically requires availability of tuning data, or environment-specific knowledge that may not be available in practice, e.g., Lipschitz continuity, known number of change points, or a variation budget.  The regime of practical interest is a non-stationary one in which no such tuning is possible and prior structural knowledge is not known beforehand.

Recently, time series foundation models (TSFMs) such as Chronos and TimesFM
\citep{ansari2024chronos,das2023timesfm} pretrained on a large, diverse corpus of time series have shown remarkable capacity to produce probabilistic forecasts in a zero-shot manner. This paper asks \emph{whether we can use an off-the-shelf pretrained representation of temporal structure for robust decision making in non-stationary environments} avoiding the need to explicitly specify algorithm hyperparameters that encode or depend on structural information about the non-stationary environment. In this work we leverage powerful, pretrained TSFMs for predicting future rewards and make decisions with a simple epsilon-greedy decision rule. Our key findings are as follows:

\textbf{(1) A TSFM forecaster with a simple epsilon-greedy decision rule matches or outperforms baseline non-stationary bandit algorithms evaluated across a range of hyperparameters.} 
On $948$ environments generated from four synthetic families and four real-world time series datasets, TSFMs with epsilon-greedy achieves the lowest regret against nine baseline bandit algorithms evaluated at a range of hyperparameters. This motivates future work on leveraging more sophisticated decision rules combined with TSFM predictions to improve performance further.

\begin{figure}[t]
\centering
\vspace{-10mm}
\includegraphics[width=0.9\textwidth]{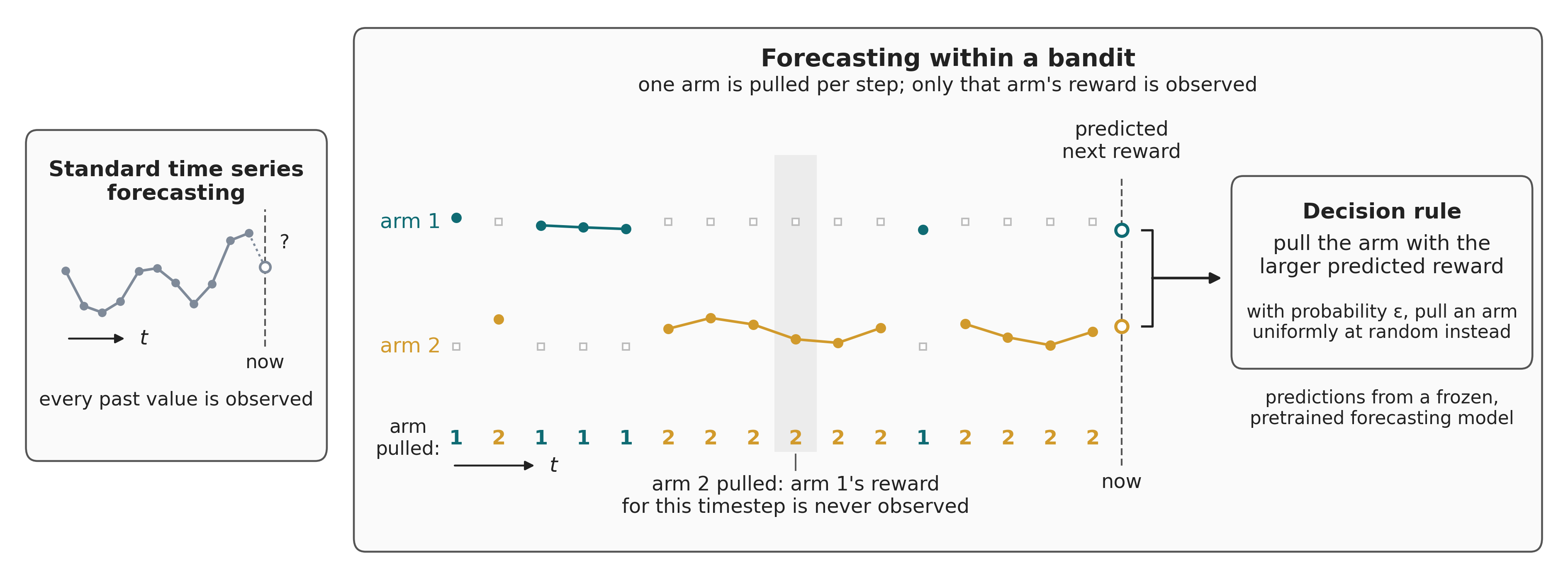}
\caption{\textbf{Forecast-then-decide.} In the non-stationary bandit problem, at each timestep, only the selected arm's rewards are revealed. Thus, the historical time series of rewards for each arm is only intermittently observed. Our algorithm selects actions using $\varepsilon$-greedy with the highest predicted reward at the next timestep.}

\label{fig:schematic}
\vspace{-5mm}
\end{figure}

\textbf{(2) How the forecaster handles missing data materially affects bandit performance.} At each timestep, the bandit observes only the reward of the arm it selected (Figure~\ref{fig:schematic}), so each arm's reward history is an intermittently observed time series. A TSFM trained on largely complete time series must nonetheless forecast from this incomplete history. We find that replacing native missing-value handling with either of two simple imputation strategies significantly increases regret.

\vspace{-8pt}
\section{Background and Related work}
\label{sec:related}
\vspace{-5pt}

\textbf{Problem Setting.} A non-stationary bandit environment consists of arms $a \in [K] \triangleq \{ 1 \dots K\}$ that each carry a latent mean reward $\mu_{t,a}$ that drifts with the round $t = 1, \dots, T$. The noisy reward $R_{t,a}$ has mean $\mathbb{E}[R_{t,a}] = \mu_{t,a}$. At each round $t$, the algorithm pulls an arm $A_t \in [K]$ and observes the realised reward $R_t \triangleq R_{t,A_t}$. The algorithm uses the history $H_{t-1} \triangleq \{ (A_{t'}, R_{t'}) \}_{t'=1}^{t-1}$ to inform its decision $A_t$. An algorithm $\pi$ is scored by its cumulative \emph{dynamic} regret against the per-round optimum $A_t^{*} = \argmax_{a \in [K]} \mu_{t,a}$. The dynamic regret of $\pi$ is $\mathcal{R}(\pi) \triangleq \mathbb{E}_{\pi} \big[ \sum_{t=1}^{T} \bigl( R_{t,A_t^*} - R_{t,A_t} \bigr) \big]$.

\textbf{Non-stationary Bandit Algorithms.}
Classical non-stationary bandit algorithms encode knowledge of the non-stationary environment's variation through hyperparameters. Passive-forgetting methods (D-UCB, SW-UCB, Exp3.S) \citep{kocsis2006discounted, garivier2011,auer2002nonstochastic} discount or truncate history using a discount rate or window, fixing the scale over which the past is presumed informative; active-detection methods use information on the magnitude and frequency of change
for each arm and reset at detected change-points \citep{liu2018change,cao2019nearly}; meta-tuning involves specifying a second bandit to tune hyperparameters of the first \citep{cheung2019learning,ding2022syndicated}.
Recent work avoids
hyperparameters, adapting to
nonstationarity without prior knowledge of its magnitude or frequency: \citet{auer2019adaptively} track an unknown number of change points. \citet{chenLuoWei2019} give a parameter-free contextual algorithm that
assumes access to an empirical risk minimizing oracle, \citet{wei2021nonstationary} give a black-box reduction that schedules restarts of stationary base algorithms, and \citet{suk2022tracking} use an elimination-based algorithm that removes arms periodically when they are estimated to begin incurring significant regret.
A separate line uses future time series predictions to inform exploration and decision-making, which in practice may be unknown or misspecified:
rotting and restless bandits \citep{levine2017,whittle1988}, time-varying Gaussian-process bandits \citep{bogunovic2016time}, autoregressive bandits
\citep{chen2023non,bacchiocchi2024autoregressive} and predictive sampling \citep{liu2023nonstationary}.

\textbf{Bandits that Leverage Pretrained Sequence Models.} A second body of work moves the knowledge of the environment into pretraining.
Decision-Pretrained Transformers \citep{lee2023supervised} presuppose optimal-action labels, and algorithm distillation \citep{laskin2022ad} access to expert demonstrations or the means to approximately construct them. TS-Gen \citep{zhang2026contextual} impute future, unobserved outcomes with a model learned offline to implement Thompson Sampling. While TS-Gen mentions decision-making in non-stationary settings, the practical algorithm they present assumes stationarity and does not handle the intermittently missing data issue depicted in Figure \ref{fig:schematic}. Similarly, PFN-TS \citep{tan2026pfn} uses a martingale difference approach with TabPFN \citep{hollmann2023tabpfn} to quantify uncertainty and explore via Thompson Sampling. PFN-TS focuses on decision-making in stationary environments where rewards from a given arm are exchangeable over time.

\vspace{-8pt}

\section{Methodology and Experimental Design}
\label{sec:method}
\vspace{-5pt}

We use a \textbf{forecast-then-decide} framework, as depicted in Figure~\ref{fig:schematic}. At round $t$, each arm $a$ has a trajectory of past rewards with missing values: $\{ R_{t'} : t' < t, A_{t'} = a \}$. Specifically, the trajectory for arm $a$ has a missing value whenever action $a$ was not selected in the previous $t-1$ rounds. We construct a time series for each arm with \code{NaN} values, e.g., $R_{1,a}$, $R_{2,a}$, \code{NaN}, \code{NaN}, $R_{5,a}$ for action sequences $A_1 = A_2 = A_5 = a$ and $A_3, A_4 \not= a$. The TSFM forecasts the next mean reward $\hat{\mu}_{t,a}$ from this sequence.\footnote{Note, in practice we approximate $\hat{\mu}_{t,a}$ with the median of the TSFM's predictive distribution for computational reasons.}
We use an epsilon-greedy strategy that plays the arm with the highest predicted mean reward $\arg\max_a \hat{\mu}_{t,a}$ with probability $1-\varepsilon$ and an arm uniformly at random with probability $\varepsilon$. In order to keep the evaluation simple $\varepsilon \in \{0, 0.1, 0.2\}$ is fixed in advance.
\[
\mathbb{P}(A_t = a \mid H_{t-1}) =
\begin{cases}
    1-\epsilon(K-1)/K & \mathrm{if}~a = \arg\max_a \hat{\mu}_{t,a} \\
    \varepsilon/K & \mathrm{otherwise}
\end{cases}.
\]
We use \code{Chronos-2} ($119.5$M parameters) \citep{chronos2} for our TSFM because it handles missing/\code{NaN} values natively, which not every foundation model does (e.g., TimesFM \citep{das2023timesfm} does not). We use \code{Chronos-2} with two variants: \emph{univariate} (\code{UV}) forecasting where each arm forecast from its own history alone, and \emph{multivariate} (\code{MV}) where all $K$ arms are forecasted jointly. 
We additionally include results with \code{AutoARIMA} and \code{AutoETS} as the predictive backbones, as well as a smaller and faster TSFM, \code{Chronos-Bolt} ($47.7$M) \citep{ansari2024chronos}  in Appendix~\ref{app:bolt}.

\begin{figure}[H]
    \vspace{-2mm}
    \centering
    \includegraphics[width=0.7\linewidth]{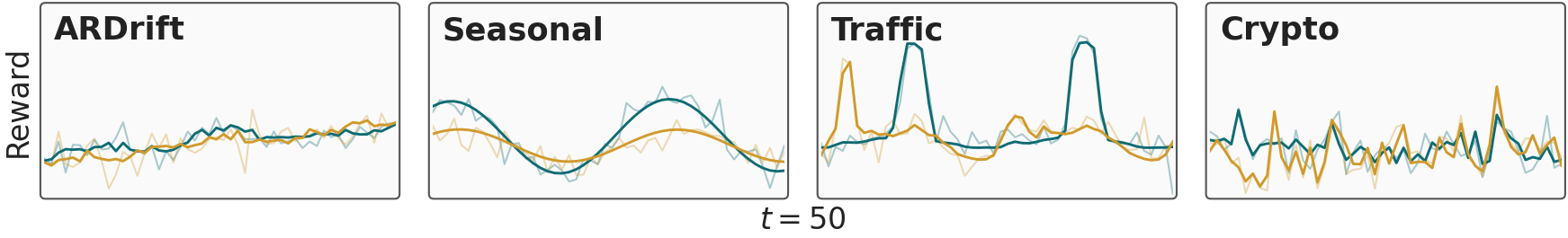}
    \vspace{-2.5mm}
    \caption{Example $K=2$ of two synthetic, and two real-data environments mean and added noise.}
    \vspace{-1mm}
    \label{fig:env_tiny_var7_1}
\end{figure}

\textbf{Environments.} Each environment instantiates the $K$-armed problem
over $T = 500$ rounds: arm $a$'s latent mean $\mu_{t,a}$ is
drawn from one of eight sources (four synthetic and four from real-data panels) and its realised reward $R_{t,a}$ adds noise
(Student-$t_5$). The four synthetic families are \code{ARDrift}, a near-integrated
autoregression, \code{GPDrift}, \code{Mixed}, and \code{Seasonal} (Figure~\ref{fig:env_tiny_var7_1}, Appendix~\ref{app:envs}). 
The four real datasets are multivariate time series; we make each series one arm.
The four datasets are: the Monash \code{traffic} panel of hourly freeway occupancy \citep{godahewa2021monash}; \code{M5} retail demand (dept. store and item) \citep{makridakis2022m5};
and Binance \code{crypto} trading volume.
A data source (synthetic family or real dataset), an arm count $K \in \{2,4,6\}$, the volatility profile, and correlation between arms (i.e., coupling level)
specify an \emph{environment class}; in total
$948$ environment variants. Each algorithm is replayed five times in each environment under different seeds.
Details are in Appendix~\ref{app:envs}, \ref{app:protocol}.

\vspace{-9pt}

\textbf{Baselines.} We compare against nine baseline bandit algorithms. Seven are
designed for non-stationary environments: D-UCB and SW-UCB
\citep{kocsis2006discounted,garivier2011}, which discount and truncate
history respectively; the analogous D-TS \citep{raj2017taming} and SW-TS
\citep{trovo2020sliding}; the adversarial Exp3.S
\citep{auer2002nonstochastic}; and GP-UCB \citep{srinivas2009gaussian} and
GP-TS \citep{chowdhury2017kernelized}, which place a Gaussian-process
posterior over the time index. Two are stationary, UCB1
\citep{auer2002finite} and Thompson sampling (TS) \citep{agrawal2012}. Each baseline is
evaluated at a range of hyperparameter configurations, with the global optimum guaranteed inclusion ($486$ in total,
each run on every environment; Appendix~\ref{app:baselines}).

\textbf{Handling missing values.} Because only the pulled arm is observed each round, every arm's history is an intermittently-observed time series (Figure~\ref{fig:schematic}). However, most TSFMs are trained to make predictions using fully observed time series. The cleanest option is a forecaster with a \emph{native} missing-value interface, which ingests the series directly with unobserved steps marked \code{NaN}; this is our default, and the reason we adopt \code{Chronos-2}, since not every foundation model supports it (e.g.\ TimesFM \citep{das2023timesfm} does not). A forecaster without this capacity therefore requires imputation of the series before forecasting. We consider two simple methods: \emph{self-imputation} fills each unobserved step with the model's own most recent prediction for that arm, and \emph{linear interpolation} fills each run of missing steps with the straight line between the two observations that bracket it. These are a deliberately minimal initial exploration of the alternatives to native handling of missing values. We report the comparison in Appendix~\ref{app:pipelines}.

\section{Results}
\label{sec:results}

\vspace{-5pt}

\begin{figure}[t]
\vspace{-8mm}
\centering
\includegraphics[width=0.85\textwidth]{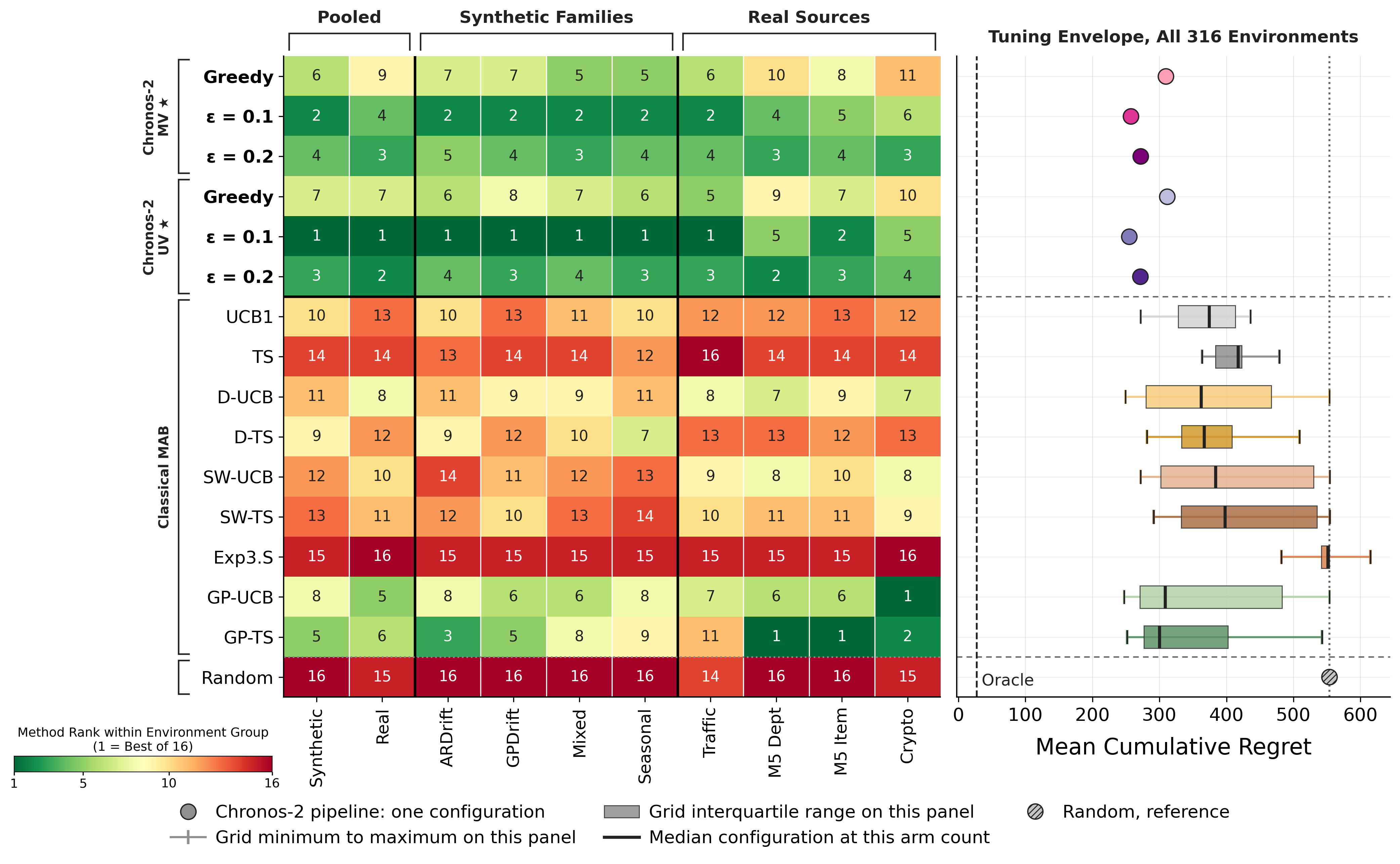}
\vspace{-2mm}
\caption{\textbf{Regret for $K = 6$, pooled over all $316$ environments.}
\emph{Left:} the rank of each method within every environment group, with baselines ranked at their median performance (see Comparison protocol, \S\ref{sec:results}). \emph{Right:} pooled mean
regret $\mathcal{R}(\pi)$ (\S\ref{sec:related}) across hyperparameter configurations. Each Chronos-2 algorithm has one configuration and is a single point; each baseline algorithm is drawn as its entire hyperparameter grid (\S\ref{app:baselines}).
MV $=$ multivariate, UV $=$ univariate.
\vspace{-5pt}}
\label{fig:levels}
\vspace{-2mm}
\end{figure}

\textbf{Reporting conventions.} Results are reported per \emph{data
source} (four synthetic and four real-datasets; see \S\ref{sec:method}) and per arm count $K$; \emph{pooled mean regret} is
cumulative regret $\mathcal{R}(\pi)$ averaged over all environments for one value of $K$
(\S\ref{app:protocol}).
Each baseline algorithm has several hyperparameters (for configurations see Table~\ref{tab:grids}); the \emph{best}, \emph{median} and \emph{worst} configurations are computed using the pooled mean regret for each $K$.
Figure \ref{fig:levels} \textit{(right)} depicts performance across hyperparameter configurations.

\textbf{Chronos-2 $\varepsilon$-greedy algorithms attain the lowest
regret against the baselines at their median-performing configurations.}
Figure~\ref{fig:levels} shows $K = 6$; the same pattern holds at
$K = 2, 4$ (Appendix~\ref{app:extra}). With every baseline at its median
configuration, a \code{Chronos-2} $\varepsilon$-greedy algorithm
records the lowest pooled regret on the synthetic and real strata at all three arm counts, and the four \code{Chronos-2} $\varepsilon$-greedy variants hold
the top four positions by mean rank. The strongest,
\code{Chronos-2 UV} at $\varepsilon = 0.1$, has $15$\% lower regret than strongest
baseline, \code{GP-TS}, at $K = 6$ ($254.6$ against $300.2$).

\textbf{The comparison across the baselines' full hyperparameter range.}
We rank all $15$ methods within each data source with
every baseline algorithm entered at its best, its median, or its worst
configuration. Averaged over the eight sources and three arm counts $K$,
\code{Chronos-2 UV} at $\varepsilon = 0.1$ attains a mean rank of $2.04$
of $15$ against the median configuration baselines, falling below fifth in no
source at any $K$.
Against the best hyperparameter configurations (selected after running each configuration in the evaluation environment)
the two strongest
baselines outperform the TSFM-based algorithms: D-UCB attains mean rank $4.04$ and GP-UCB $4.71$,
against $4.88$ for \code{Chronos-2 UV at $\varepsilon = 0.1$}. The same two baseline algorithms fall to
$12.17$ and $12.38$ at their worst configurations. 
Performance of these baseline algorithms is determined by hyperparameter configurations that must be made before deployment.
In contrast, \emph{Chronos-2 UV, $\varepsilon = 0.1$ achieves comparable performance
with a single fixed policy, without
environment-specific parameters that must be chosen in advance.}

\textbf{Exploration matters.} Setting $\varepsilon = 0$ (greedy) raises
pooled mean regret by $25.0$\% (\code{Chronos-2 MV}) and $26.4$\%
(\code{Chronos-2 UV}) relative to $\varepsilon = 0.1$. This change is larger than either change of
forecaster measured in this study: exchanging \code{Chronos-2} for the
smaller \code{Chronos-Bolt} moves pooled mean regret by $2.7$--$5.3$\%,
and exchanging it for \code{AutoARIMA} or \code{AutoETS} by
$16$--$18$\% (Appendices~\ref{app:bolt},
\ref{app:classical-forecasters}). Between the two nonzero $\varepsilon$ choices, $\varepsilon = 0.1$ attains the lower pooled mean regret overall, and is only outperformed by $\varepsilon = 0.2$ in a selected number of the real-data environments.

\textbf{Native missing-value handling beats the imputation methods tested.} Replacing native \code{NaN} handling with either imputation strategy of \S\ref{sec:method}, measured on our strongest configuration \code{Chronos-2 UV}, increases regret: at $\varepsilon \in \{0.1, 0.2\}$ self-imputation raises pooled mean regret by $15$--$34$\% and linear interpolation by $10$--$25$\% (Appendix~\ref{app:pipelines}).

\section{Discussion}
\label{sec:discussion}

We investigate the use of TSFMs for decision-making in non-stationary bandit problems and compare them to baseline MAB algorithms that require specifying algorithm hyperparameters encoding structural knowledge of the environment. We found that in the majority of environments tested from both synthetic and real-world time series data, TSFMs with a simple $\varepsilon$-greedy decision rule outperformed a variety of classical non-stationary bandit algorithms evaluated across a range of hyperparameters. 

The simplicity of the method also bounds what the results establish. Firstly, the approach removes environment-specific hyperparameters but still requires choosing the exploration rate $\varepsilon$. Moreover, performance of TSFMs for decision-making would likely improve under more sophisticated decision rules that leverage the TSFM's own predictive uncertainty. Such rules are only as sound as the forecaster's calibration under bandit feedback, where missingness is induced by the policy itself. Whether models pretrained on largely complete series represent this staleness faithfully remains an open question for future work. Moreover, whether more complex imputation strategies than the two we considered would improve performance over native handling of missingness is an interesting direction for future work. 

More broadly, the small regret gap between Chronos-2 and the smaller Chronos-Bolt suggests that forecast accuracy, the criterion by which these models are trained and judged, may be an imperfect proxy for decision quality in this setting, since a greedy choice depends only on which arm's forecast is largest, motivating decision-aware evaluation. Finally, since the cost of inference at each decision grows with both the number of arms and the length of the context, extending these findings to larger action spaces, longer horizons and latency-constrained deployments is an important direction for future work.

\bibliographystyle{plainnat}
\bibliography{references}

\begin{thebibliography}{33}
\providecommand{\natexlab}[1]{#1}
\providecommand{\url}[1]{\texttt{#1}}
\expandafter\ifx\csname urlstyle\endcsname\relax
  \providecommand{\doi}[1]{doi: #1}\else
  \providecommand{\doi}{doi: \begingroup \urlstyle{rm}\Url}\fi

\bibitem[Agrawal and Goyal(2012)]{agrawal2012}
Shipra Agrawal and Navin Goyal.
\newblock Analysis of {T}hompson sampling for the multi-armed bandit problem.
\newblock In \emph{Conference on Learning Theory (COLT)}, 2012.

\bibitem[Ansari et~al.(2024)Ansari, Stella, Turkmen, Zhang, Mercado, Shen,
  Shchur, Rangapuram, Arango, Kapoor, Zschiegner, Maddix, Wang, Mahoney,
  Torkkola, Wilson, Bohlke-Schneider, and Wang]{ansari2024chronos}
Abdul~Fatir Ansari, Lorenzo Stella, Caner Turkmen, Xiyuan Zhang, Pedro Mercado,
  Huibin Shen, Oleksandr Shchur, Syama~Sundar Rangapuram, Sebastian~Pineda
  Arango, Shubham Kapoor, Jasper Zschiegner, Danielle~C. Maddix, Hao Wang,
  Michael~W. Mahoney, Kari Torkkola, Andrew~Gordon Wilson, Michael
  Bohlke-Schneider, and Yuyang Wang.
\newblock Chronos: Learning the language of time series.
\newblock \emph{Transactions on Machine Learning Research}, 2024.

\bibitem[Ansari et~al.(2025)Ansari, Shchur, K{\"u}ken, Auer, Han, Mercado,
  Rangapuram, Shen, Stella, Zhang, Goswami, Kapoor, Maddix, Guerron, Hu, Yin,
  Erickson, Desai, Wang, Rangwala, Karypis, Wang, and
  Bohlke-Schneider]{chronos2}
Abdul~Fatir Ansari, Oleksandr Shchur, Jaris K{\"u}ken, Andreas Auer, Boran Han,
  Pedro Mercado, Syama~Sundar Rangapuram, Huibin Shen, Lorenzo Stella, Xiyuan
  Zhang, Mononito Goswami, Shubham Kapoor, Danielle~C. Maddix, Pablo Guerron,
  Tony Hu, Junming Yin, Nick Erickson, Prateek~Mutalik Desai, Hao Wang, Huzefa
  Rangwala, George Karypis, Yuyang Wang, and Michael Bohlke-Schneider.
\newblock Chronos-2: From univariate to universal forecasting, 2025.
\newblock arXiv:2510.15821.

\bibitem[Auer et~al.(2002{\natexlab{a}})Auer, Cesa-Bianchi, and
  Fischer]{auer2002finite}
Peter Auer, Nicol{\`o} Cesa-Bianchi, and Paul Fischer.
\newblock Finite-time analysis of the multiarmed bandit problem.
\newblock \emph{Machine Learning}, 47:\penalty0 235--256, 2002{\natexlab{a}}.

\bibitem[Auer et~al.(2002{\natexlab{b}})Auer, Cesa-Bianchi, Freund, and
  Schapire]{auer2002nonstochastic}
Peter Auer, Nicol{\`o} Cesa-Bianchi, Yoav Freund, and Robert~E. Schapire.
\newblock The nonstochastic multiarmed bandit problem.
\newblock \emph{SIAM Journal on Computing}, 32\penalty0 (1):\penalty0 48--77,
  2002{\natexlab{b}}.

\bibitem[Auer et~al.(2019)Auer, Gajane, and Ortner]{auer2019adaptively}
Peter Auer, Pratik Gajane, and Ronald Ortner.
\newblock Adaptively tracking the best bandit arm with an unknown number of
  distribution changes.
\newblock In \emph{Conference on Learning Theory (COLT)}, 2019.

\bibitem[Bacchiocchi et~al.(2024)Bacchiocchi, Genalti, Maran, Mussi, Restelli,
  Gatti, and Metelli]{bacchiocchi2024autoregressive}
Francesco Bacchiocchi, Gianmarco Genalti, Davide Maran, Marco Mussi, Marcello
  Restelli, Nicola Gatti, and Alberto~Maria Metelli.
\newblock Autoregressive bandits.
\newblock In \emph{International Conference on Artificial Intelligence and
  Statistics (AISTATS)}, 2024.

\bibitem[Bogunovic et~al.(2016)Bogunovic, Scarlett, and
  Cevher]{bogunovic2016time}
Ilija Bogunovic, Jonathan Scarlett, and Volkan Cevher.
\newblock Time-varying {G}aussian process bandit optimization.
\newblock In \emph{International Conference on Artificial Intelligence and
  Statistics (AISTATS)}, 2016.

\bibitem[Cao et~al.(2019)Cao, Wen, Kveton, and Xie]{cao2019nearly}
Yang Cao, Zheng Wen, Branislav Kveton, and Yao Xie.
\newblock Nearly optimal adaptive procedure with change detection for
  piecewise-stationary bandit.
\newblock In \emph{International Conference on Artificial Intelligence and
  Statistics (AISTATS)}, 2019.

\bibitem[Chen et~al.(2023)Chen, Golrezaei, and Bouneffouf]{chen2023non}
Qinyi Chen, Negin Golrezaei, and Djallel Bouneffouf.
\newblock Non-stationary bandits with auto-regressive temporal dependency.
\newblock In \emph{Advances in Neural Information Processing Systems
  (NeurIPS)}, 2023.

\bibitem[Chen et~al.(2019)Chen, Lee, Luo, and Wei]{chenLuoWei2019}
Yifang Chen, Chung-Wei Lee, Haipeng Luo, and Chen-Yu Wei.
\newblock A new algorithm for non-stationary contextual bandits: Efficient,
  optimal and parameter-free.
\newblock In Alina Beygelzimer and Daniel Hsu, editors, \emph{Proceedings of
  the Thirty-Second Conference on Learning Theory (COLT)}, volume~99 of
  \emph{Proceedings of Machine Learning Research}, pages 696--726. PMLR, 2019.

\bibitem[Cheung et~al.(2019)Cheung, Simchi-Levi, and Zhu]{cheung2019learning}
Wang~Chi Cheung, David Simchi-Levi, and Ruihao Zhu.
\newblock Learning to optimize under non-stationarity.
\newblock In \emph{International Conference on Artificial Intelligence and
  Statistics (AISTATS)}, 2019.

\bibitem[Chowdhury and Gopalan(2017)]{chowdhury2017kernelized}
Sayak~Ray Chowdhury and Aditya Gopalan.
\newblock On kernelized multi-armed bandits.
\newblock In \emph{International Conference on Machine Learning (ICML)}, 2017.

\bibitem[Das et~al.(2024)Das, Kong, Sen, and Zhou]{das2023timesfm}
Abhimanyu Das, Weihao Kong, Rajat Sen, and Yichen Zhou.
\newblock A decoder-only foundation model for time-series forecasting.
\newblock In \emph{International Conference on Machine Learning (ICML)}, 2024.

\bibitem[Ding et~al.(2022)Ding, Kang, Liu, Lee, Hsieh, and
  Sharpnack]{ding2022syndicated}
Qin Ding, Yue Kang, Yi-Wei Liu, Thomas C.~M. Lee, Cho-Jui Hsieh, and James
  Sharpnack.
\newblock Syndicated bandits: A framework for auto tuning hyper-parameters in
  contextual bandit algorithms.
\newblock In \emph{Advances in Neural Information Processing Systems
  (NeurIPS)}, 2022.

\bibitem[Garivier and Moulines(2011)]{garivier2011}
Aur{\'e}lien Garivier and Eric Moulines.
\newblock On upper-confidence bound policies for switching bandit problems.
\newblock In \emph{Algorithmic Learning Theory (ALT)}, 2011.

\bibitem[Godahewa et~al.(2021)Godahewa, Bergmeir, Webb, Hyndman, and
  Montero-Manso]{godahewa2021monash}
Rakshitha Godahewa, Christoph Bergmeir, Geoffrey~I. Webb, Rob~J. Hyndman, and
  Pablo Montero-Manso.
\newblock Monash time series forecasting archive.
\newblock In \emph{NeurIPS Datasets and Benchmarks Track}, 2021.

\bibitem[Hollmann et~al.(2023)Hollmann, M{\"u}ller, Eggensperger, and
  Hutter]{hollmann2023tabpfn}
Noah Hollmann, Samuel M{\"u}ller, Katharina Eggensperger, and Frank Hutter.
\newblock {TabPFN}: A transformer that solves small tabular classification
  problems in a second.
\newblock In \emph{International Conference on Learning Representations
  (ICLR)}, 2023.

\bibitem[Kocsis and Szepesv{\'a}ri(2006)]{kocsis2006discounted}
Levente Kocsis and Csaba Szepesv{\'a}ri.
\newblock Discounted {UCB}.
\newblock In \emph{2nd PASCAL Challenges Workshop}, 2006.

\bibitem[Laskin et~al.(2023)Laskin, Wang, Oh, Parisotto, Spencer, Steigerwald,
  Strouse, Hansen, Filos, Brooks, Gazeau, Sahni, Singh, and Mnih]{laskin2022ad}
Michael Laskin, Luyu Wang, Junhyuk Oh, Emilio Parisotto, Stephen Spencer,
  Richie Steigerwald, DJ~Strouse, Steven Hansen, Angelos Filos, Ethan Brooks,
  Maxime Gazeau, Himanshu Sahni, Satinder Singh, and Volodymyr Mnih.
\newblock In-context reinforcement learning with algorithm distillation.
\newblock In \emph{International Conference on Learning Representations
  (ICLR)}, 2023.

\bibitem[Lee et~al.(2023)Lee, Xie, Pacchiano, Chandak, Finn, Nachum, and
  Brunskill]{lee2023supervised}
Jonathan Lee, Annie Xie, Aldo Pacchiano, Yash Chandak, Chelsea Finn, Ofir
  Nachum, and Emma Brunskill.
\newblock Supervised pretraining can learn in-context reinforcement learning.
\newblock In \emph{Advances in Neural Information Processing Systems
  (NeurIPS)}, 2023.

\bibitem[Levine et~al.(2017)Levine, Crammer, and Mannor]{levine2017}
Nir Levine, Koby Crammer, and Shie Mannor.
\newblock Rotting bandits.
\newblock In \emph{Advances in Neural Information Processing Systems
  (NeurIPS)}, 2017.

\bibitem[Liu et~al.(2018)Liu, Lee, and Shroff]{liu2018change}
Fang Liu, Joohyun Lee, and Ness Shroff.
\newblock A change-detection based framework for piecewise-stationary
  multi-armed bandit problem.
\newblock In \emph{AAAI Conference on Artificial Intelligence}, 2018.

\bibitem[Liu et~al.(2023)Liu, Van~Roy, and Xu]{liu2023nonstationary}
Yueyang Liu, Benjamin Van~Roy, and Kuang Xu.
\newblock Nonstationary bandit learning via predictive sampling.
\newblock In \emph{International Conference on Artificial Intelligence and
  Statistics (AISTATS)}, 2023.

\bibitem[Makridakis et~al.(2022)Makridakis, Spiliotis, and
  Assimakopoulos]{makridakis2022m5}
Spyros Makridakis, Evangelos Spiliotis, and Vassilios Assimakopoulos.
\newblock The {M5} competition: Background, organization, and implementation.
\newblock \emph{International Journal of Forecasting}, 38\penalty0
  (4):\penalty0 1325--1336, 2022.

\bibitem[Raj and Kalyani(2017)]{raj2017taming}
Vishnu Raj and Sheetal Kalyani.
\newblock Taming non-stationary bandits: A {B}ayesian approach.
\newblock \emph{arXiv preprint arXiv:1707.09727}, 2017.

\bibitem[Srinivas et~al.(2010)Srinivas, Krause, Kakade, and
  Seeger]{srinivas2009gaussian}
Niranjan Srinivas, Andreas Krause, Sham Kakade, and Matthias Seeger.
\newblock Gaussian process optimization in the bandit setting: No regret and
  experimental design.
\newblock In \emph{International Conference on Machine Learning (ICML)}, 2010.

\bibitem[Suk and Kpotufe(2022)]{suk2022tracking}
Joe Suk and Samory Kpotufe.
\newblock Tracking most significant arm switches in bandits.
\newblock In Po-Ling Loh and Maxim Raginsky, editors, \emph{Proceedings of the
  Thirty-Fifth Conference on Learning Theory (COLT)}, volume 178 of
  \emph{Proceedings of Machine Learning Research}. PMLR, 2022.

\bibitem[Tan et~al.(2026)Tan, Ng, Deng, Loganathan, Zhang, and
  Chakraborty]{tan2026pfn}
Yan~Shuo Tan, Kenyon Ng, Ruizhe Deng, Sumetha Loganathan, Qiong Zhang, and
  Bibhas Chakraborty.
\newblock {PFN-TS}: {T}hompson sampling for contextual bandits via prior-data
  fitted networks, 2026.
\newblock arXiv:2605.10137.

\bibitem[Trov{\`o} et~al.(2020)Trov{\`o}, Paladino, Restelli, and
  Gatti]{trovo2020sliding}
Francesco Trov{\`o}, Stefano Paladino, Marcello Restelli, and Nicola Gatti.
\newblock Sliding-window {T}hompson sampling for non-stationary settings.
\newblock \emph{Journal of Artificial Intelligence Research}, 68:\penalty0
  311--364, 2020.

\bibitem[Wei and Luo(2021)]{wei2021nonstationary}
Chen-Yu Wei and Haipeng Luo.
\newblock Non-stationary reinforcement learning without prior knowledge: An
  optimal black-box approach.
\newblock In \emph{Conference on Learning Theory (COLT)}, 2021.

\bibitem[Whittle(1988)]{whittle1988}
Peter Whittle.
\newblock Restless bandits: Activity allocation in a changing world.
\newblock \emph{Journal of Applied Probability}, 25A:\penalty0 287--298, 1988.

\bibitem[Zhang et~al.(2025)Zhang, Cai, Namkoong, and
  Russo]{zhang2026contextual}
Kelly~W. Zhang, Tianhui Cai, Hongseok Namkoong, and Daniel Russo.
\newblock Contextual {T}hompson sampling via generation of missing data.
\newblock In \emph{Advances in Neural Information Processing Systems
  (NeurIPS)}, 2025.

\end{thebibliography}

\clearpage
\appendix

\section*{Appendix overview}
Environment generation (Appendix \ref{app:envs}), the evaluation protocol
(Appendix \ref{app:protocol}), the baseline algorithm hyperparameter configurations (Appendix \ref{app:baselines}), the foundation model details and the
imputation ablation (Appendix \ref{app:pipelines}), the ablation
forecasters (Appendix \ref{app:classical-forecasters}), additional results
(Appendix \ref{app:extra}), example environment draws (Appendix \ref{app:env-examples}), computational comparisons (Appendix \ref{app:compute}).

\section{Environment generation}
\label{app:envs}

Constants: horizon $T = 500$; no evaluation warm-up.
Regret is counted from the first round, including the forced 5 rounds of round-robin.

\subsection{Reward law, common to all sources}
\label{app:reward}

Both synthetic and real-data latent trajectories pass through the same law.
Rewards are
\[
  R_{t,a} \;=\; \mu_{t,a} \;+\; Z_{t,a}\cdot \mathrm{scale}_{t,a},
  \qquad
  \mathrm{scale}_{t,a} \;=\; \frac{\sigma}{\sqrt{\nu/(\nu-2)}}\; s_{t,a},
\]
with $Z_{t,a} \overset{\mathrm{iid}}{\sim} t_{\nu}$, $\nu = 5$. The
$\sqrt{\nu/(\nu-2)}$ divisor rescales the Student-$t$ draw to unit variance,
so $\sigma$ is the root mean square noise level; heavy tails ($\nu = 5$). The volatility profile
$s_{t,a}$ is normalised so that $\frac{1}{T}\sum_{t=1}^{T} s_{t,a}^{2} = 1$
and takes two levels on the synthetic classes: \code{homo}, under which
$s_{t,a} \equiv 1$, and \code{time}, under which $s_{t,a} = s_{t} =
\exp(0.6\,g_{t})$ for every arm, with $g$ a smooth zero-mean unit-variance
Gaussian-process path of lengthscale $T/8$ shared across arms.

Means are standardised before noise is added. Synthetic trajectories
are standardised pooled over arms and time; the real-data panels are
standardised per arm over each arm's own window (\S\ref{app:real}).

\subsection{Synthetic families: generative equations}
\label{app:synthetic}

Each family draws its structural parameters once per environment and
simulates $K$ trajectories of length $T$; an environment class is therefore
a distribution over processes. Throughout,
$\mathrm{LogU}(l, u)$ denotes the log-uniform distribution on $[l, u]$. Example environment draws in Appendix ~\ref{app:env-examples}.

\paragraph{\code{ARDrift}.} An AR(3) whose characteristic polynomial is
factored so the dominant root is a free parameter,
\[
  \phi(B) \;=\; (1 - \lambda B)\,\varphi(B),
  \qquad \lambda \sim \mathcal{U}(0.99,\ 1.00),
\]
with the stationary short-lag factor $\varphi$ drawn by mapping partial
autocorrelations $\psi_i \sim \mathcal{N}(0, 0.25^2)$ (clipped to
$\pm 0.95$) through the Levinson--Durbin recursion. The simulated series is
normalised to unit \emph{pooled} standard deviation and a per-arm linear drift is added to the
normalised series $x_{t,a}$,
\[
  \mu_{t,a} = x_{t,a} + d_a\, t/T, \qquad
  d_a \sim \mathcal{N}(0, \delta^2), \quad
  \delta = \mathrm{interp}\bigl(\lambda;\ [0.990, 0.997, 1.000] \mapsto
  [4, 2, 1]\bigr),
\]
drift raised as mean reversion is raised so that leader churn stays
comparable across $\lambda$ and the root isolates the integration regime
rather than confounding it with churn. With $\lambda$ near one the process
is near-integrated and the last observed value is close to the one-step
conditional mean.

\paragraph{\code{GPDrift}.} $\mu_{\cdot,a} \sim \mathcal{GP}(0,
k_{\mathrm{RBF}})$ with $k_{\mathrm{RBF}}(t,t') = \exp(-(t-t')^2/2\ell^2)$
and $\ell \sim \mathrm{LogU}(T/60,\ T/8)$, i.e.\ $8$ to $62$ steps at
$T = 500$. Smooth, locally predictable drift with no closed-form optimal
predictor.

\paragraph{\code{Seasonal}.}
\[
  \mu_{t,a} = w_a \sin\!\left(\tfrac{2\pi t}{P} + \phi_a\right) + b_a t,
  \qquad P \sim \mathrm{LogU}(T/40,\ T/4),
\]
with amplitude $w_a \sim \mathcal{N}(1, 0.25^2)$, phase $\phi_a \sim
\mathcal{U}(0, 2\pi)$ and trend $b_a \sim \mathcal{N}(0, (2/T)^2)$ per arm,
and the period shared within an environment: $12.5$ to $125$ steps, i.e.\
$4$ to $40$ completed cycles.

\paragraph{\code{Mixed}.} Four additive components, every parameter drawn
\emph{per arm}:
\[
  \mu_{t,a} = \underbrace{b_a t}_{\text{trend}}
  + \underbrace{\textstyle\sum_{j=1}^{m} w_{aj}\sin(2\pi t/P_{aj} +
  \phi_{aj})}_{\text{calendar seasonality}}
  + \underbrace{0.6\, c_{t,a}}_{\text{level shifts}}
  + \underbrace{0.12\, u_{t,a}}_{\text{AR(1) residual}},
\]
with $b_a \sim \mathcal{N}(0,(2/T)^2)$; $m \sim \mathcal{U}\{1,2\}$ periods
$P_{aj} \in \{T/10, T/5\}$, amplitudes $w_{aj} \sim |\mathcal{N}(0,1)|$,
phases uniform; $c_{\cdot,a}$ piecewise constant with $\mathcal{N}(0,1)$
levels and $\mathrm{Poisson}(\eta T)$ change points, $\eta T \sim
\mathcal{U}(2,12)$; and $u_{\cdot,a}$ an AR(1) with $\rho_a \sim
\mathrm{Beta}(20,2)$ scaled to unit stationary variance, down-weighted
because leader churn is driven by the fastest-varying component rather than
the largest. Because the component mix is per-arm, one arm of an
environment can be a near-pure trend while its neighbour is dominated by
level shifts.

\paragraph{Coupling.} Arms are correlated by mixing in a shared component
simulated from the same family with the same parameters,
\[
  \mu_{t,a} = \sqrt{\alpha}\,\mu^{\mathrm{common}}_{t} +
  \sqrt{1-\alpha}\,\mu^{\mathrm{idio}}_{t,a},
  \qquad \alpha \in \{0,\ 0.5\}
  \quad (\text{\code{independent}, \code{correlated}}),
\]
the common component drawn even at $\alpha = 0$ so the idiosyncratic stream
stays aligned across coupling levels and the two levels of a class differ
in the mixing weight alone.

\subsection{Environment acceptance bands}
\label{app:bands}

A draw is rejected only where the
decision problem degenerates (based on $\mu$). Four statistics are screened (Table~\ref{tab:bands}). This matters most for the real-data panels, 
where a naive
window draw can produce stretches that are all zeros or a single permanently
dominant arm.

\begin{table}[h]
\centering
\caption{Acceptance bands on the latent means. $\Delta(t)$ is the
best-minus-runner-up gap in $\mu$ at step $t$}
\label{tab:bands}
\small
\begin{tabular}{lllP{4.9cm}}
\toprule
Statistic & Band & At $K=6$ & Rejects \\
\midrule
\code{leader\_changes}   & $[2,\ T/K]$      & $[2, 83]$
  & a static problem, or one whose leader is never observable \\
\addlinespace
\code{max\_leader\_frac} & $< 1/K + 0.55$   & $< 0.717$
  & a single arm dominating the run \\
\addlinespace
\code{mean\_gap\_snr}    & $[0.25,\ 3.0]$   & same
  & arms indistinguishable, or trivially separated \\
\addlinespace
\code{near\_tie\_frac}   & $< 0.60$         & same
  & a run mostly undecidable, $\Delta(t)/\sigma < 0.1$ \\
\bottomrule
\end{tabular}
\end{table}

\emph{The churn ceiling
$T/K$ is not applied to the real-data panels,} because they violate it consistently. 
At $K \geq 5$ the real-data sources
turn their leadership over $1.5$--$7.7\times$ faster than the ceiling admits,
so enforcing it would delete the sources. 

\subsection{Real-data panels: sources, windowing, arm selection}
\label{app:real}

A real-data panel becomes a bandit environment by treating each series as an
arm; series are used as recorded, each environment reads all its arms over one contiguous window, and
windows and arm subsets are drawn \emph{disjointly} across the environments of
a class, so two environments of one panel share neither a time block nor a
series.

\begin{table}[h]
\centering
\caption{The four real-data panels. \emph{Blocks}: disjoint windows of length
$T=500$ at native frequency. \emph{Subsets}: disjoint arm subsets the panel is
partitioned into. \emph{Seeds}: environments drawn per class before either axis
would repeat (a structural ceiling).}
\label{tab:sources}
\small
\begin{tabular}{lrrrrr}
\toprule
Panel & Series & Observations & Blocks & Subsets & Seeds \\
\midrule
\code{traffic}        & 862     & 17{,}544 & 35 & 20 & 20 \\
\code{m5:dept\_store} & 70      & 1{,}941  & 3  & 4  & 12 \\
\code{m5:item}        & 3{,}049 & 1{,}941  & 3  & 4  & 12 \\
\code{crypto}         & 204     & 28{,}642 & 57 & 34 & 34 \\
\bottomrule
\end{tabular}
\end{table}

\paragraph{Sources.} \code{traffic} is the Monash \code{traffic\_hourly} panel
\citep{godahewa2021monash}: $862$ San Francisco Bay freeway occupancy sensors,
hourly, 2015--2016, with strong daily and weekly cycles shared across sensors.
The two \code{M5} panels \citep{makridakis2022m5} aggregate daily
unit sales over $1{,}941$ days to department $\times$ store ($70$ series,
$0.3\%$ zeros) and to item summed over stores ($3{,}049$ series, $29\%$ zeros);
the sparser item-store level ($70.7\%$ zeros) and the narrow category-store
level ($30$ series) were excluded as degenerate. \code{crypto} is assembled
from Binance spot klines: the most liquid USDT pairs at $15$-minute resolution
from 2025-10-21 (immediately after Chronos-2's October 2025 release, so the
panel postdates every backbone's training data), excluding stablecoin and leveraged-token pairs,
giving $204$ series over $28{,}642$ bars.

\paragraph{Standardisation.} Real-data $\mu$ is $z$-scored \emph{per arm}. Occupancy and sales levels differ by orders of magnitude
between series.

\paragraph{No contamination between real-data panels and pretraining data.}
\code{traffic} and \code{M5} are explicitly held out of the enumerated Chronos-2
corpora; \code{crypto} postdates every backbone's training data.

\subsection{The grid, and the two seed axes}
\label{app:replication}

Each of the eight sources runs at $K \in \{2,4,6\}$ and two coupling levels;
the synthetic sources additionally at two noise levels. One combination of
source, arm count, coupling and noise is an \emph{environment class}: $12$
classes per synthetic family, $6$ per real-data panel, $72$ in all.
Environments per real-data class are the structural ceilings of
Table~\ref{tab:sources} ($20$ \code{traffic}, $12$ \code{M5}, $34$ \code{crypto}) and $10$ for each synthetic family (chosen, not a structural ceiling),
giving $948$ environments; the counts differ by source because they are set by
how many disjoint (window, arm subset) pairs the source affords, and drawing
past the ceiling would silently reuse an environment.

Two seed axes are distinct and aggregated in order. The \emph{environment seed}
controls the structural draw (parameters, window, arms, rejection outcome); the
\emph{bandit seed} controls the realised Student-$t$ noise and the policy's
exploration randomness. Every environment is replayed at five bandit seeds.

\section{Evaluation protocol}
\label{app:protocol}

\paragraph{The oracle floor is not zero.} Every run opens with a forced
round-robin of $5K$ pulls, charged to every method including an oracle in
possession of $\mu$.

\paragraph{Aggregation.} Bandit seeds within an environment, environments
within a class, classes weighted equally; levels are compared only within an
arm-count block, raw regret not being comparable across $K$. 

\section{The baseline algorithms: hyperparameter configurations}
\label{app:baselines}

The baseline algorithms are specified by three objects: a roster of nine
algorithms, a hyperparameter grid for each, and a protocol naming which
grid member a figure reports. Table~\ref{tab:grids} lists, for every
algorithm, every hyperparameter searched and the values it takes.
\S\ref{app:memory-ladder} and \S\ref{app:scale-ladder} construct the two
ladders from which all nine grids are built, \S\ref{app:grids-by-method}
specifies each algorithm's grid in turn, \S\ref{app:fixed} records the
quantities held fixed, and \S\ref{app:named-member} states the selection
protocol.

The global optimum across all environments was guaranteed inclusion. Hyperparameter grids were expanded repeatedly to ensure that the best-performing configuration for each baseline algorithm across all environments was not at the edge of any grid search.

\begin{table}[h]
\centering
\caption{Every hyperparameter searched, by algorithm. The memory grid is
the ladder $\mathcal{H} = \{2, 5, 10, 25, 50, 100, 250, 500\}$ of
\S\ref{app:memory-ladder}, mapped through the closed form shown; every
scale parameter is gridded as $\theta^{*} \times \mathcal{M}$ with
$\mathcal{M} = \{\nicefrac{1}{32}, \nicefrac{1}{16}, \nicefrac18,
\nicefrac14, \nicefrac12, 1, 2, 4, 8\}$ and centre $\theta^{*}$ in
parentheses (derivations in Table~\ref{tab:thetastar}). The last column is
the size of the algorithm's grid.}
\label{tab:grids}
\small
\setlength{\tabcolsep}{4.5pt}
\begin{tabular}{lllcr}
\toprule
Algorithm & Memory parameter & Memory grid & Scale parameter center ($\theta^{*}$) & Configurations \\
\midrule
UCB1   & none                        & --                              & $c$ ($\sqrt{2}$)  & $9$  \\
TS     & none                        & --                              & $v$ ($1$)         & $9$  \\
D-UCB  & discount $\gamma = 1 - 1/h$ & $h \in \mathcal{H}$             & $c$ ($\sqrt{2}$)  & $72$ \\
SW-UCB & window $\tau = h$           & $h \in \mathcal{H}$             & $c$ ($\sqrt{2}$)  & $72$ \\
D-TS   & discount $\gamma = 1 - 1/h$ & $h \in \mathcal{H}$             & $v$ ($1$)         & $72$ \\
SW-TS  & window $\tau = h$           & $h \in \mathcal{H}$             & $v$ ($1$)         & $72$ \\
Exp3.S & mixing $\alpha = 1/h$       & $h \in \mathcal{H}$             & $\gamma_{\mathrm{exp}}$ ($0.280$) & $72$ \\
GP-UCB & lengthscale $\ell = h$      & $h \in \mathcal{H},\ h \le 100$ & $\sqrt{\beta}$ ($4.500$) & $54$ \\
GP-TS  & lengthscale $\ell = h$      & $h \in \mathcal{H},\ h \le 100$ & $\beta$ ($1$)     & $54$ \\
\midrule
Total  &                             &                                 &                   & $486$ \\
\bottomrule
\end{tabular}
\end{table}

\subsection{The memory ladder}
\label{app:memory-ladder}

Every parameter governing \emph{how fast the algorithm forgets} is mapped
onto a single shared, log-spaced effective-memory axis
\[
  h \in \mathcal{H} = \{2,\ 5,\ 10,\ 25,\ 50,\ 100,\ 250,\ 500\} \text{ steps}
  \qquad (0.4\%\text{ to }100\%\text{ of } T),
\]
via the exact closed-form effective memory of each estimator: a discount
$\gamma = 1 - 1/h$ (an exponential filter's total weight is
$1/(1-\gamma)$), a window $\tau = h$, Exp3.S's mixing rate $\alpha = 1/h$
(weights reset on a timescale $1/\alpha$), and a GP lengthscale
$\ell = h$. 

\subsection{The scale ladder and its centres}
\label{app:scale-ladder}

Every parameter governing \emph{how much optimism or posterior width the
algorithm carries} is gridded multiplicatively around that algorithm's
theory-prescribed constant $\theta^{*}$, evaluated once at the reference
point $K = 5$, $T = 500$:
\[
  \theta^{*} \times \mathcal{M}, \qquad
  \mathcal{M} = \{\tfrac{1}{32},\ \tfrac{1}{16},\ \tfrac18,\ \tfrac14,\
  \tfrac12,\ 1,\ 2,\ 4,\ 8\},
\]
nine rungs spanning a factor of $256$, symmetric on the log scale.
Table~\ref{tab:thetastar} derives the five centres.

\begin{table}[h]
\centering
\caption{The centres $\theta^{*}$ of the scale ladders, evaluated at $K=5$,
$T=500$. $\theta^{*}$ is not the same kind of object across families: for
Exp3.S and GP-UCB it is derived from a regret bound and computable from
$(K, T, \delta)$; for the UCB family it is the conventional constant; for the
Thompson family a unit scale.}
\label{tab:thetastar}
\small
\setlength{\tabcolsep}{4pt}
\begin{tabular}{llP{3.6cm}lr}
\toprule
Algorithms & Parameter & $\theta^{*}$ & Type & Value \\
\midrule
UCB1, D-UCB, SW-UCB & $c$ & $\sqrt{2}$ & convention \citep{auer2002finite} & $1.414$ \\
TS, D-TS, SW-TS & $v$ & $1$ & unit scale$^{\dagger}$ & $1.000$ \\
GP-TS & $\beta$ & $1$ & unit scale & $1.000$ \\
Exp3.S & $\gamma_{\mathrm{exp}}$ & $\min\!\bigl(1, \sqrt{(K\ln(KT))/T}\bigr)$ &
  derived \citep{auer2002nonstochastic} & $0.280$ \\
GP-UCB & $\sqrt{\beta}$ & $\sqrt{2\log(KT/\delta)}$, $\delta = 0.1$ &
  derived \citep{srinivas2009gaussian} & $4.500$ \\
\bottomrule
\end{tabular}
\end{table}

\noindent $^{\dagger}$For both the UCB and Thompson families the scale
is the assumed observation-noise SD. The true noise SD is $0.45$ in every
class, so neither anchor is correctly scaled, deliberately, since an
untuned algorithm is not told $\sigma$. The correctly scaled value lies
inside both ladders, between the $\nicefrac14$ and $\nicefrac12$
multipliers, and is therefore searched even though it is not an anchor.
Exp3.S carries the only $K$-dependent centre; its ladder around the
$K = 5$ anchor spans $0.009$ to $2.24$ and contains the $K = 2$ and
$K = 6$ anchors with room on both sides. For GP-UCB the constant is pinned
at its largest, most conservative value $\beta_T$ rather than the growing
schedule $\beta_t$.

\subsection{Per-method specification}
\label{app:grids-by-method}

Each algorithm's grid is the cross product of its rows in
Table~\ref{tab:grids}; every configuration runs on every environment.

\paragraph{UCB1 (stationary control).} The index is the arm's sample mean
plus $c\sqrt{2\log t/N_{t,a}}$, with $N_{t,a}$ the arm's pull count. One
hyperparameter is searched: the bonus multiplier $c$, on the scale ladder
about $\sqrt{2}$, i.e.\ $c \in \{0.044, \ldots, 11.3\}$. Nine
configurations.

\paragraph{TS (stationary control).} Gaussian Thompson sampling from a
posterior over each arm's mean, formed from the arm's entire history. One
hyperparameter is searched: the assumed observation-noise SD $v$, on the
scale ladder about $1$, i.e.\ $v \in \{0.031, \ldots, 8\}$. Nine
configurations.

\paragraph{D-UCB.} UCB1's index computed from exponentially discounted
counts and means. Two hyperparameters are searched: the discount
$\gamma = 1 - 1/h$ over the memory ladder, i.e.\ $\gamma \in \{0.5,\ 0.8,\
0.9,\ 0.96,\ 0.98,\ 0.99,\ 0.996,\ 0.998\}$, and the bonus multiplier $c$
as in UCB1. $8 \times 9 = 72$ configurations.

\paragraph{SW-UCB.} UCB1's index computed over the last $\tau$ rounds
alone. Two hyperparameters are searched: the window $\tau = h \in
\{2, \ldots, 500\}$ and the bonus multiplier $c$ as in UCB1. $72$
configurations.

\paragraph{D-TS.} TS with exponentially discounted sufficient statistics.
Two hyperparameters are searched: the discount $\gamma = 1 - 1/h$ as in
D-UCB and the assumed noise SD $v$ as in TS. $72$ configurations.

\paragraph{SW-TS.} TS with the posterior formed over the last $\tau$
rounds alone. Two hyperparameters are searched: the window $\tau = h$ as
in SW-UCB and the assumed noise SD $v$ as in TS. $72$ configurations.

\paragraph{Exp3.S.} Adversarial exponential reweighting with per-step
uniform mixing. Two hyperparameters are searched: the mixing rate
$\alpha = 1/h \in \{0.5,\ 0.2,\ 0.1,\ 0.04,\ 0.02,\ 0.01,\ 0.004,\
0.002\}$, which sets the timescale on which the weights reset, and the
exploration rate $\gamma_{\mathrm{exp}}$, on the scale ladder about the
derived centre $0.280$, i.e.\ $\gamma_{\mathrm{exp}} \in \{0.009, \ldots,
2.24\}$. $72$ configurations.

\paragraph{GP-UCB.} An independent GP posterior over the time index per
arm, played by upper confidence bound. Two hyperparameters are searched:
the RBF lengthscale $\ell = h \in \{2,\ 5,\ 10,\ 25,\ 50,\ 100\}$, which
sets how far in time an observation remains informative, and the
confidence-width multiplier $\sqrt{\beta}$, on the scale ladder about the
derived centre $4.500$. $6 \times 9 = 54$ configurations.

\paragraph{GP-TS.} The same per-arm GP posterior, played by Thompson
sampling. Two hyperparameters are searched: the lengthscale $\ell$ as in
GP-UCB and the posterior-width multiplier $\beta$, on the scale ladder
about $1$. $54$ configurations.

\subsection{Quantities held fixed}
\label{app:fixed}

Held fixed as modelling assumptions rather than tuned: GP prior SD $1.0$;
GP assumed observation SD $0.5$ (against the true $0.45$); a cap of the
$64$ most recent observations per arm in the GP posterior (an exact GP
costs $O(m^3)$ per arm per step); GP-UCB failure probability
$\delta = 0.1$.

\subsection{Hyperparameter performance reporting}
\label{app:named-member}

A baseline bandit algorithm carries a parameter grid and a figure has to
state which member of it is being drawn. \emph{For an algorithm with
$M$ members and an arm count $K$, each member is run on every environment
in the study at that arm count, its cumulative regret is averaged over
those environments, and the $M$ resulting means are ranked from lowest to
highest.} The median configuration is the one reported in the heatmap
ranking.

The three named configurations are then held fixed and evaluated on each
environment group in turn. A rank in a heatmap cell therefore reads as
follows: the configuration achieving median performance over all
environments at this arm count attains this rank on this environment
group. The convention is chosen so that both tiers of the comparison are single
frozen configurations. 

\clearpage

\section{The time series foundation model algorithms}
\label{app:pipelines}

Settings common to all: context length $512$ steps;
quantile levels from each model's native head with no interpolation
(Chronos-2 emits $21$ levels, $0.01$--$0.99$; the Chronos-Bolt ablation nine,
$0.1$--$0.9$), of which the decision rule consumes the median alone.
Cross-item attention is disabled at every call, so that one environment's
forecast cannot depend on another's within a batch and the univariate
pipelines cannot silently recover the cross-arm channel. The forecast horizon
is one step everywhere.

\begin{table}[h]
\centering
\caption{Specifications of time series foundation models used.}
\label{tab:models}
\small
\begin{tabular}{llrl}
\toprule
Name & Checkpoint & Parameters & Conditioning \\
\midrule
Chronos-2 Multivariate & \code{amazon/chronos-2} & $119.5$M &
  all $K$ arms as one item \\
Chronos-2 Univariate & \code{amazon/chronos-2} (same weights) & $119.5$M &
  one arm per call \\
Chronos-Bolt (ablation) & \code{amazon/chronos-bolt-small} & $47.7$M &
  one arm per call \\
\bottomrule
\end{tabular}
\end{table}

\subsection{Native NaN Handling}

Bandit feedback leaves each arm observed only on the steps at which it was pulled, so the history handed to the forecaster is intermittently observed. A forecaster that handles missing values natively takes the gaps as given, as \code{Chronos-2} does throughout the paper; one that does not leaves the practitioner to fill them in first. As an initial exploration of what filling the gaps costs, and not an exhaustive study of imputation, we compare native handling against the two simplest ways of filling them. We run both as an ablation on our strongest configuration, \code{Chronos-2} Univariate, standing in for a forecaster that cannot accept \code{NaN}: each replaces the \code{native\_nan} convention over all environments, five bandit seeds and all three decision rules.

Under \code{self} (self-imputation), each unobserved step is filled with the forecaster's own one-step predictive median from the step before, so the context at $t{+}1$ contains its own earlier output. Under \code{interp} (linear interpolation), each run of consecutive unobserved steps is filled by the straight line between the two observed rewards that bracket it; in the loop this is realised as a back-fill, where a gap's steps carry forward the arm's last observed reward while the gap is open and are overwritten by the straight line between its opening and closing observations the moment the arm is next pulled. 

Table~\ref{tab:imputation-ablation} reports the results. Against \code{native\_nan}, under the $\varepsilon$-greedy rules \code{self} costs
$15$--$34$\% of regret and \code{interp} $10$--$25$\% across the three arm counts; at $\varepsilon = 0.1$, the headline rule, \code{self}
is worse in $72$ of the $72$ classes and \code{interp} in $66$. 

\begin{table}
\centering
\caption{Chronos-2 Univariate under the three missing-data conventions. Mean
regret over $948$ environments, five bandit
seeds. Aggregated as in \S\ref{app:protocol}, by decision rule and arm count
($24$ classes per $K$). $\Delta$ is the increase relative to
\code{native\_nan}; \emph{worse} counts the classes on which the workaround
records the higher regret.}
\label{tab:imputation-ablation}
\small
\setlength{\tabcolsep}{5pt}
\begin{tabular}{llrrrrrrr}
\toprule
Rule & $K$ & \code{native\_nan} & \code{self} & \code{interp} &
$\Delta_{\text{self}}$ (\%) & $\Delta_{\text{interp}}$ (\%) &
\multicolumn{2}{c}{worse (of 24)} \\
\cmidrule(lr){8-9}
 & & & & & & & \code{self} & \code{interp} \\
\midrule
$\varepsilon=0.1$ & 2 & $85.5$  & $114.5$ & $107.3$ & $+33.9$ & $+25.5$ & $24$ & $22$ \\
                  & 4 & $185.4$ & $218.0$ & $213.6$ & $+17.5$ & $+15.2$ & $24$ & $22$ \\
                  & 6 & $254.6$ & $296.1$ & $286.8$ & $+16.3$ & $+12.6$ & $24$ & $22$ \\
\addlinespace
$\varepsilon=0.2$ & 2 & $94.3$  & $113.6$ & $108.9$ & $+20.4$ & $+15.4$ & $24$ & $24$ \\
                  & 4 & $201.5$ & $231.8$ & $225.0$ & $+15.0$ & $+11.7$ & $24$ & $21$ \\
                  & 6 & $271.5$ & $312.6$ & $298.9$ & $+15.1$ & $+10.1$ & $24$ & $20$ \\
\addlinespace
greedy            & 2 & $134.1$ & $144.8$ & $185.3$ & $+8.0$  & $+38.1$ & $17$ & $24$ \\
                  & 4 & $218.7$ & $226.6$ & $286.3$ & $+3.6$  & $+30.9$ & $15$ & $24$ \\
                  & 6 & $311.4$ & $299.2$ & $359.2$ & $-3.9$  & $+15.3$ & $7$  & $24$ \\
\bottomrule
\end{tabular}
\end{table}

\section{Additional results}
\label{app:extra}

\subsubsection{K=2}

\begin{figure}[H]
\centering
\includegraphics[width=0.85\textwidth]{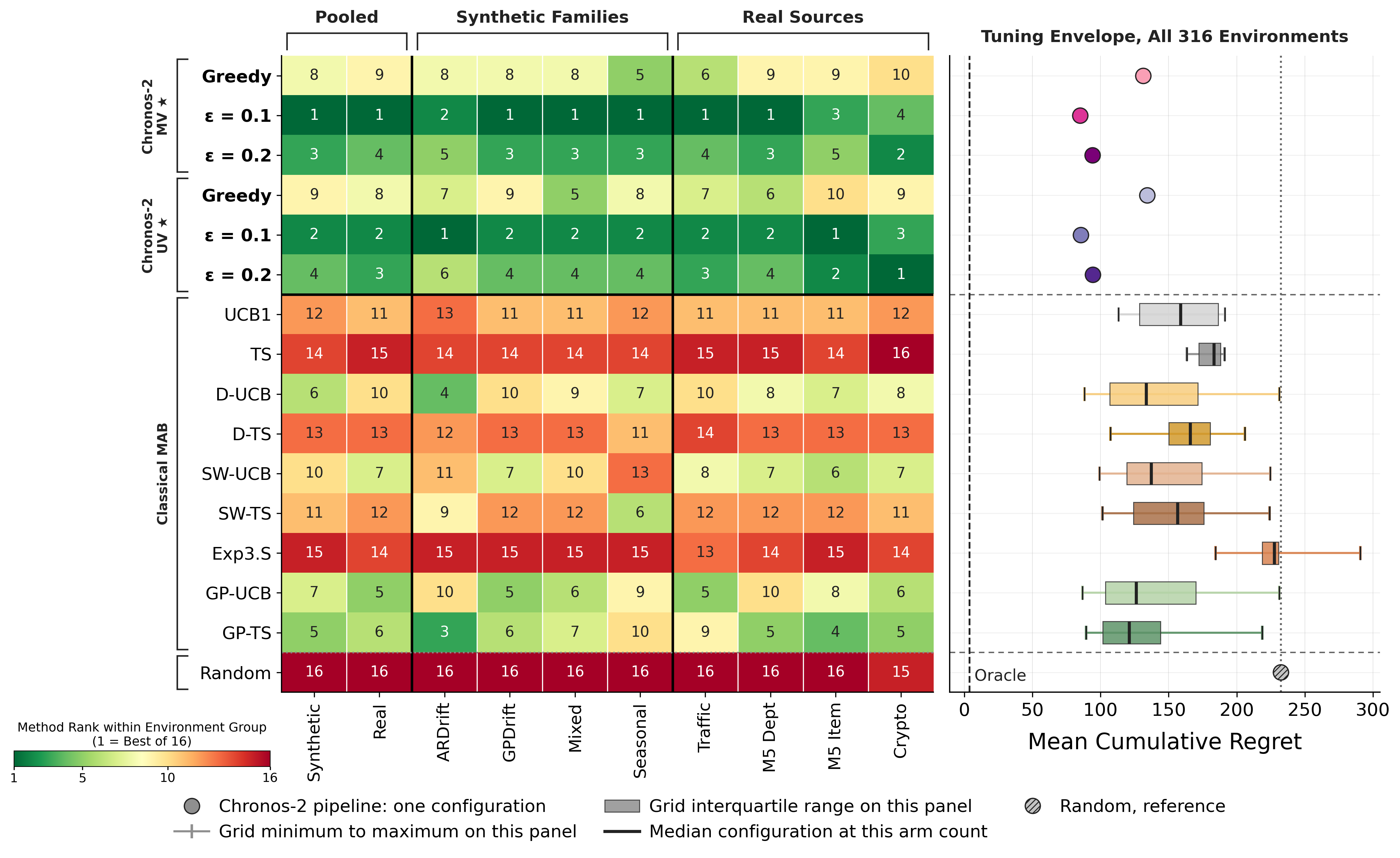}
\caption{\textbf{Results for $K = 2$, pooled over all $316$ environments.}
\emph{Left:} the rank of each method within every environment group, with baselines ranked at their median performance. \emph{Right:} mean cumulative dynamic
regret (\S\ref{sec:related}) for the same rows. Each Chronos-2 pipeline (above the
rule) has one configuration and is a single point; each baseline algorithm (below
the rule) is drawn as its entire hyperparameter grid (\S\ref{app:baselines}).
MV $=$ multivariate, UV $=$ univariate.\vspace{-5pt}}
\label{fig:combo_K2_tiered_hcbar_var1}
\end{figure}

\subsubsection{K=4}
\begin{figure}[H]
\centering
\includegraphics[width=0.85\textwidth]{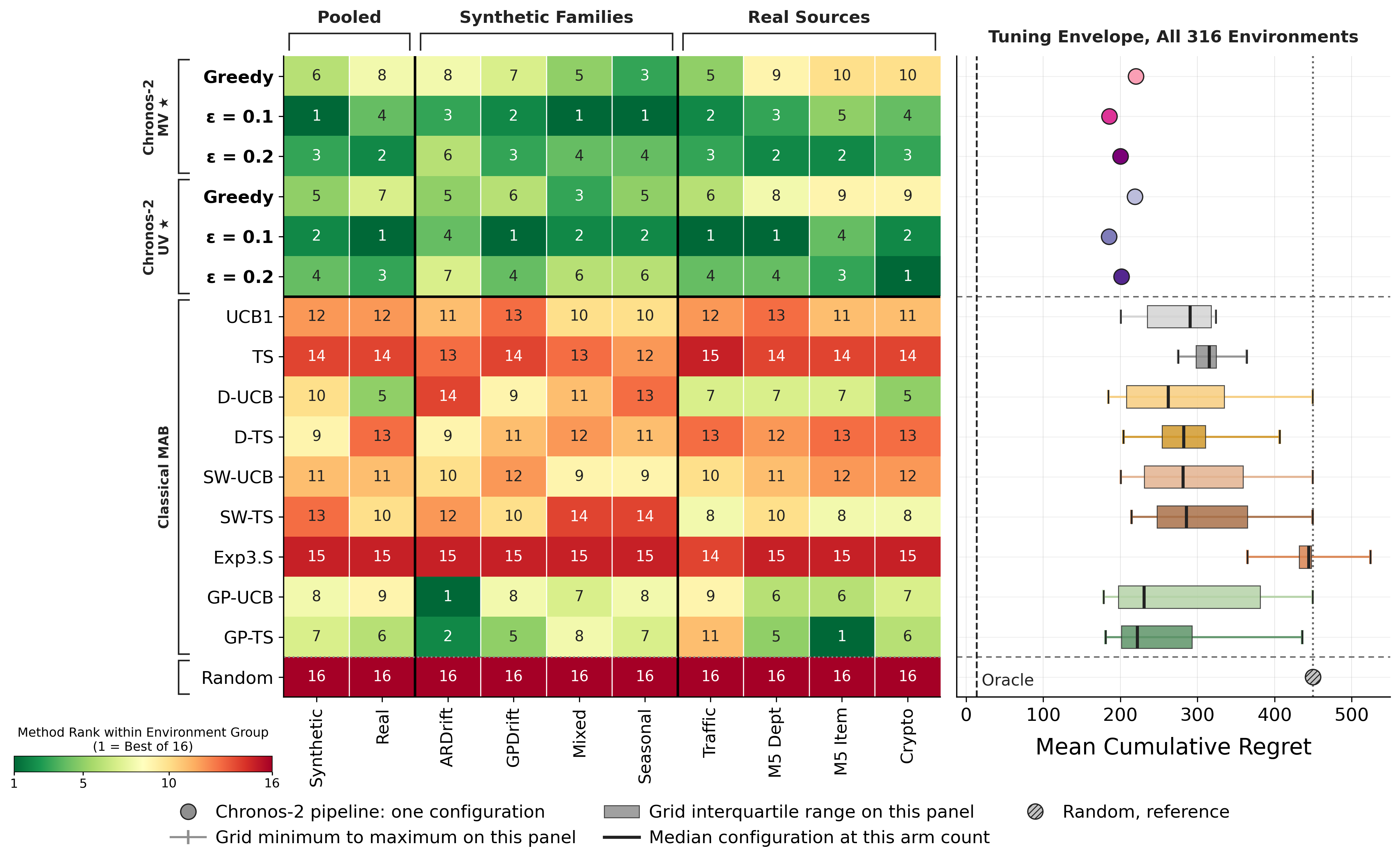}
\caption{\textbf{Results for $K = 4$, pooled over all $316$ environments.}
\emph{Left:} the rank of each method within every environment group, with baselines ranked at their median performance. \emph{Right:} mean cumulative dynamic
regret (\S\ref{sec:related}) for the same rows. Each Chronos-2 pipeline (above the
rule) has one configuration and is a single point; each baseline algorithm (below
the rule) is drawn as its entire hyperparameter grid (\S\ref{app:baselines}).
MV $=$ multivariate, UV $=$ univariate.\vspace{-5pt}}
\label{fig:combo_K4_tiered_hcbar_var1}
\end{figure}

\subsection{Chronos-Bolt: a smaller-backbone ablation}
\label{app:bolt}

Chronos-Bolt (\code{chronos-bolt-small}, $47.7$M parameters, univariate) is a smaller-backbone ablation, and
compared against Chronos-2 Univariate. Chronos-Bolt has
no multivariate mode and is therefore not compared against Chronos-2 Multivariate.

\begin{figure}[H]
\centering
\includegraphics[width=0.9\textwidth]{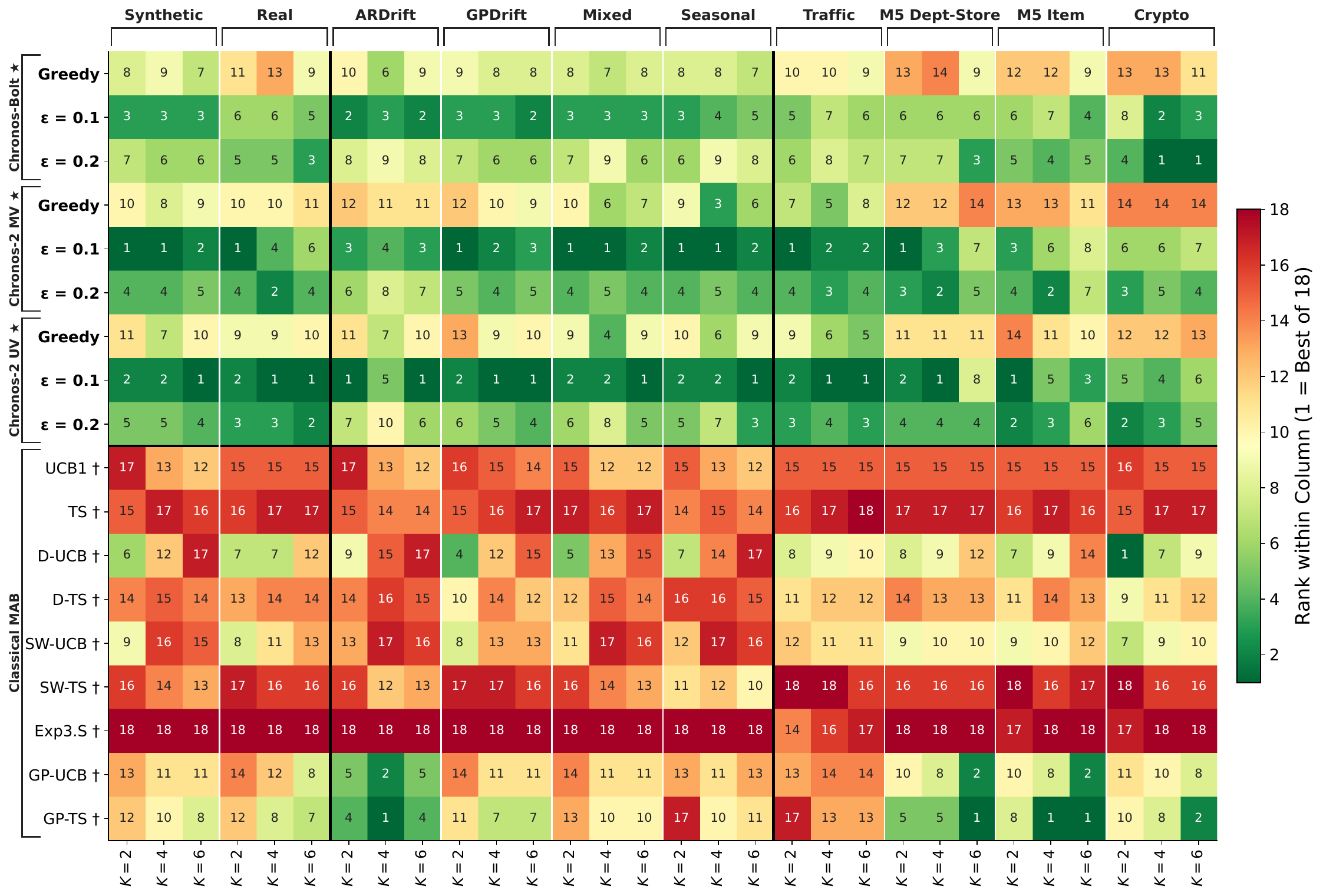}
\caption{\textbf{The backbone ablation: all three backbones against the
baseline algorithms.} MV $=$ multivariate, UV $=$ univariate. The Chronos-Bolt
$\varepsilon$-greedy pipelines sit just below the
two Chronos-2 pipelines and above the baseline MAB algorithms evaluated at their median-performing configuration.}
\label{fig:ch2uv-rank}
\end{figure}

At $\varepsilon = 0.1$, Chronos-2 Univariate records the
lower mean regret in both synthetic and real-world environments, by $5.3$, $3.8$ and
$2.7\%$ pooled at $K = 2, 4, 6$ ($4.9$--$6.4\%$ on the synthetic stratum,
$0.7$--$4.5\%$ on the real-data one). The ordering among decision rules is the
same as for Chronos-2, greedy the worst and $\varepsilon = 0.1$ the best.
Chronos-Bolt at $\varepsilon = 0.1$ ranks third overall on the synthetic
stratum and fifth to sixth on the real-data one, above the classical tier
throughout (Fig.~\ref{fig:ch2uv-rank}), at roughly a fifth of Chronos-2's
per-decision cost (Appendix~\ref{app:compute}).

\Citet{chronos2} report Chronos-2 as a substantial forecasting improvement over
Chronos-Bolt on standard benchmarks, whereas the gap measured here is on
decision regret rather than forecast error and is a few per cent. How
forecasting accuracy relates to decision quality, and whether a larger and more
accurate backbone leads to better decision making as the arm count and the staleness of the
context grow, is an interesting direction for future work.

\subsection{AutoARIMA and AutoETS}
\label{app:classical-forecasters}

We replace the TSFM with AutoARIMA and AutoETS as an ablation. Both forecasters are linear Gaussian state-space models, and the Kalman filter
handles a missing observations by skipping its update step, so bandit
feedback requires no imputation convention.

\paragraph{AutoARIMA.} Order selection, which cannot run on a series
containing \code{NaN}, uses the standard stepwise AICc search
(\code{max\_p}$\,=3$, \code{max\_q}$\,=3$, \code{max\_d}$\,=2$) on the
\emph{compressed} observed series (gaps dropped); the selected order is then
refitted by exact maximum likelihood on the \emph{original} series with the
gaps intact, so that all filtering, forecasting and uncertainty respect the
true temporal spacing. The compression is the scheme's one approximation and
is confined to the order choice.

\paragraph{AutoETS.} At season length $1$ the additive-error ETS space has
exactly three members (level; level$+$trend; level$+$damped trend), so all
three are fitted directly on the gapped series and selected by exact AIC
computed on the observed points. The additive-error restriction is required for exactness
(multiplicative-error ETS has no linear Gaussian filter) and is empirically
empty on this grid: an unrestricted selector run on the fully observed series
chooses additive error in $288$ of $288$ selections, the reward series being
$z$-scored and therefore crossing zero.

Model form and parameters are re-selected every $50$ steps, warm-started;
between refits the fitted model is re-applied exactly to the extended series at
the current parameters, preserving the Kalman treatment of the gaps. The
predictive interval widens with the time since an arm was last observed for
integrated ARIMA fits and for all ETS forms: the staleness-indexed uncertainty
a non-stationary bandit requires, obtained here by exact inference rather than
learned calibration.

\subsubsection{The \code{min\_obs} threshold}
\label{app:min-obs}

Both implementations do not fit an arm whose history holds fewer than
\code{min\_obs} observed points, and return the arm's last observed value in
place of a forecast. How the threshold ought to be set is not obvious. A low value fits arms upon
histories too short to identify the model (the reachable ARIMA order space
carries up to seven free parameters), a high one leaves revisited arms on the
fallback, and the point of balance depends upon the decision rule and the arm
count through the pull distribution, quantities unavailable before deployment.

Two values were accordingly run in full, $\code{min\_obs} = 12$ and
$\code{min\_obs} = 6$, each over the identical $948$ environments, decision
rules and seeds. We found the lower
threshold to be the weaker of the two in these experiments. Under both $\varepsilon$-greedy rules it
raises pooled regret for both forecasters at every arm count. All classical-forecaster results in this paper
are therefore reported at $\code{min\_obs} = 12$, the stronger of the two
settings tried. We do not intend to claim that this is the exhaustive tuning of this parameter. The comparison exists
to contextualise the TSFM-based bandit results,
not because the contest between forecaster families is itself the question.

\subsubsection{Results}
\label{app:cf-results}

\begin{figure}[H]
\centering
\vspace{-2mm}
\includegraphics[width=0.94\textwidth]{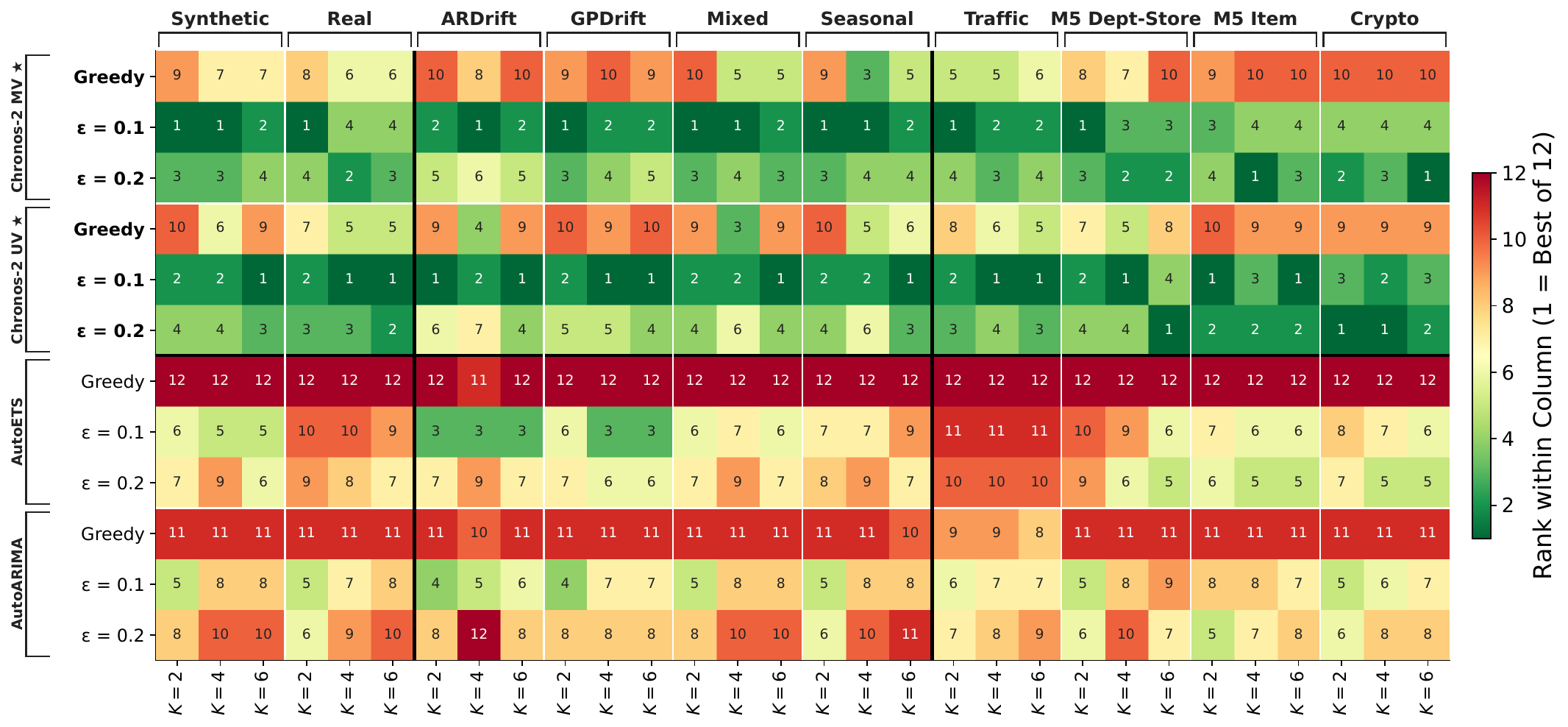}
\caption{\textbf{Performance rank of Chronos-based, AutoARIMA and  AutoETS algorithms evaluated at the three decision rules across all environments and for all $K$.}}
\label{fig:nfnn-rank}
\vspace{-2mm}
\end{figure}

Figure~\ref{fig:nfnn-rank} shows the performance of the classical forecasters at $\code{min\_obs} = 12$, the stronger of the two
settings run (\S\ref{app:min-obs}). By mean rank the four foundation-model $\varepsilon$-greedy
pipelines hold the top four places ($1.70$--$3.53$ of $12$), the classical
forecasters at $\varepsilon = 0.1$ follow ($6.63$, $6.87$), \emph{ahead} of
both greedy foundation-model pipelines ($7.63$, $7.87$). The worst-performing algorithms are the AutoETS and AutoARIMA algorithms using the greedy decision rule.

\clearpage

\section{Environment examples}
\label{app:env-examples}

\begin{figure}[H]
\centering
\includegraphics[width=0.7\textwidth]{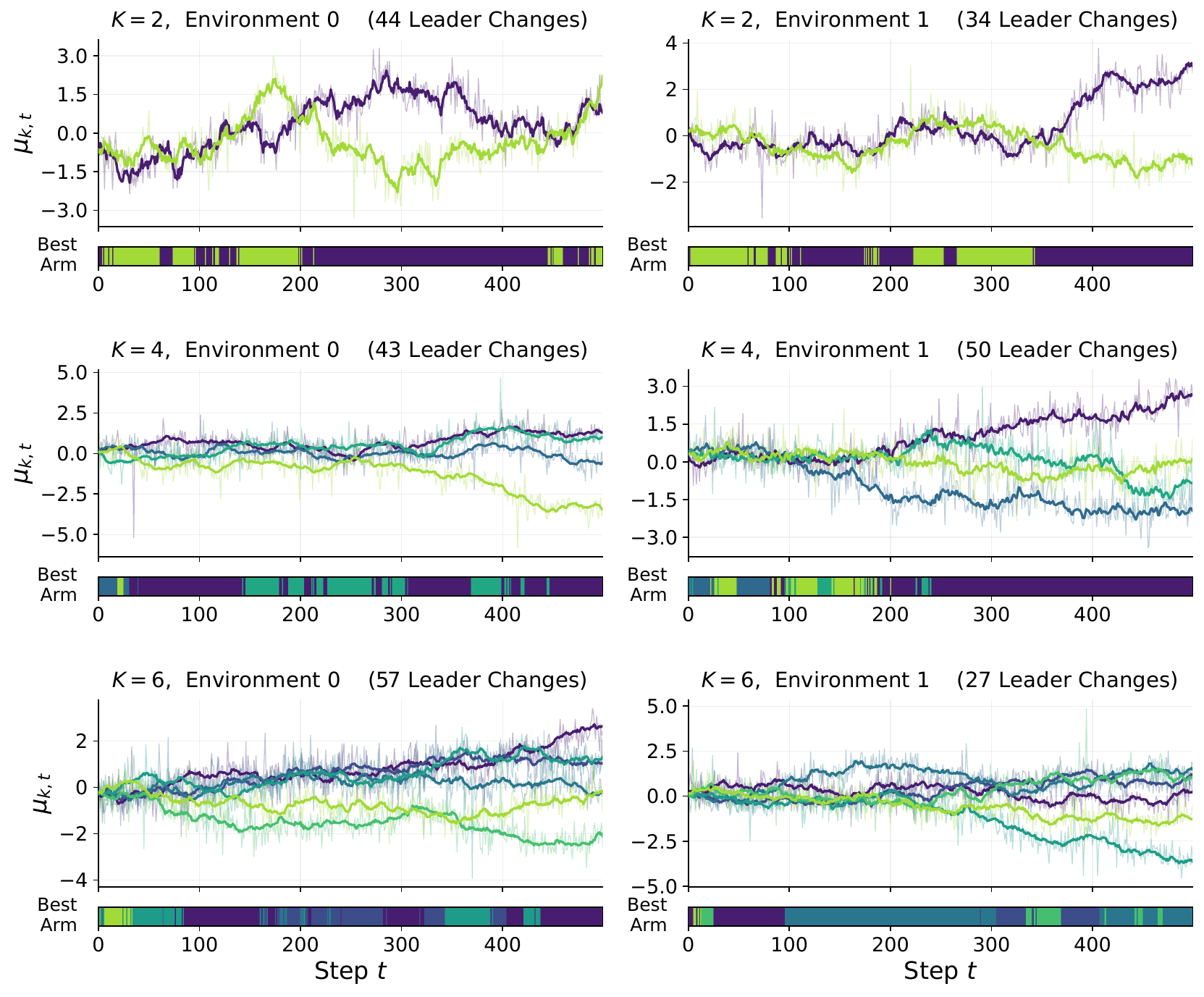}
\caption{\textbf{\code{ARDrift} example environments.} A
near-unit-root AR(3). Columns are two independent environments of one
\code{independent} class; rows are $K = 2, 4, 6$. Each panel shows the latent
mean $\mu[k,t]$ over the realised rewards $y[k,t]$ (faint), the leading arm
$\argmax_k \mu[k,t]$ beneath.}
\label{fig:env-ARDrift}
\end{figure}

\begin{figure}[H]
\centering
\includegraphics[width=0.7\textwidth]{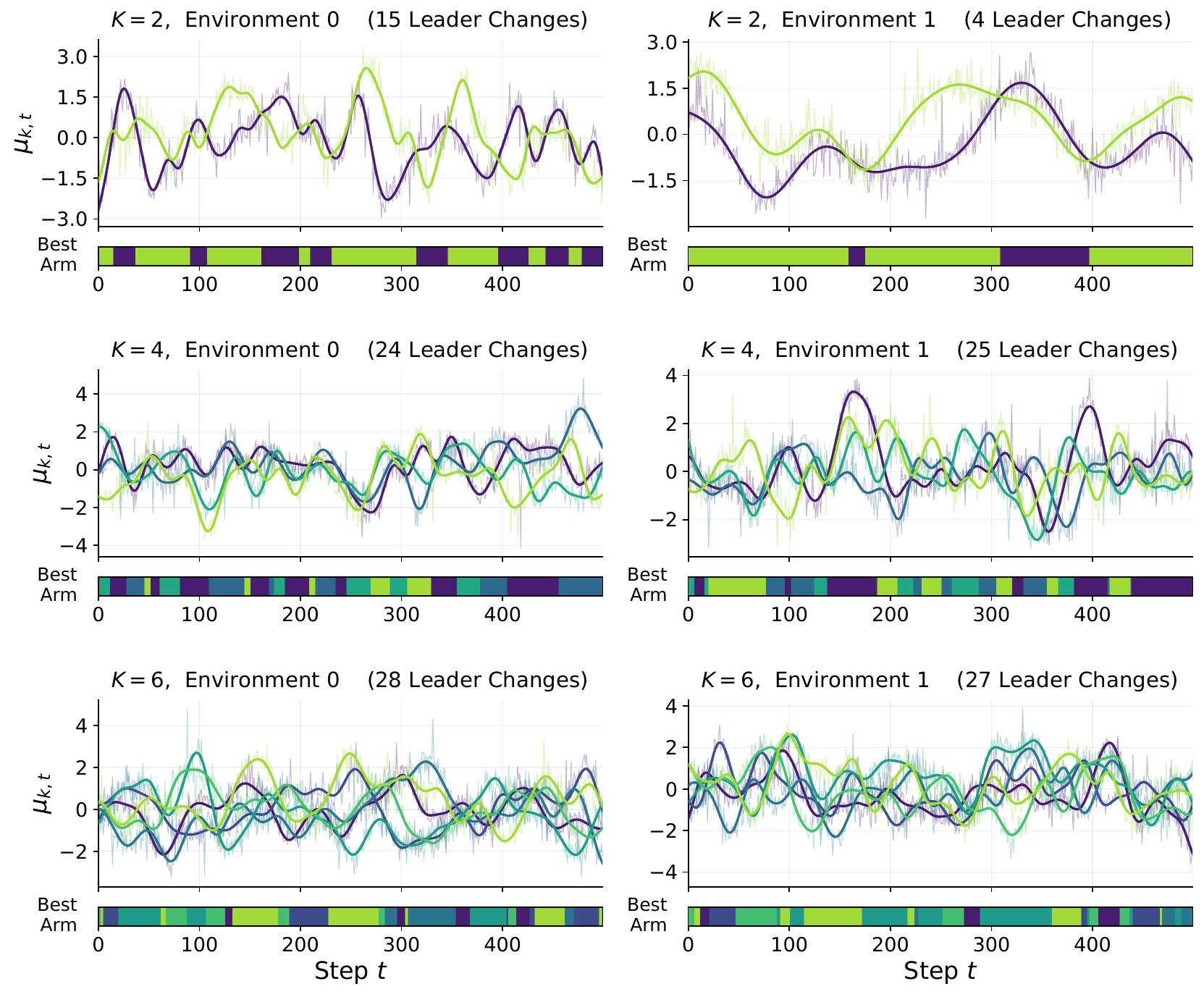}
\caption{\textbf{\code{GPDrift} example environments.} Smooth Gaussian-process. Layout as in
Fig.~\ref{fig:env-ARDrift}.}
\label{fig:env-GPDrift}
\end{figure}

\begin{figure}[H]
\centering
\includegraphics[width=0.7\textwidth]{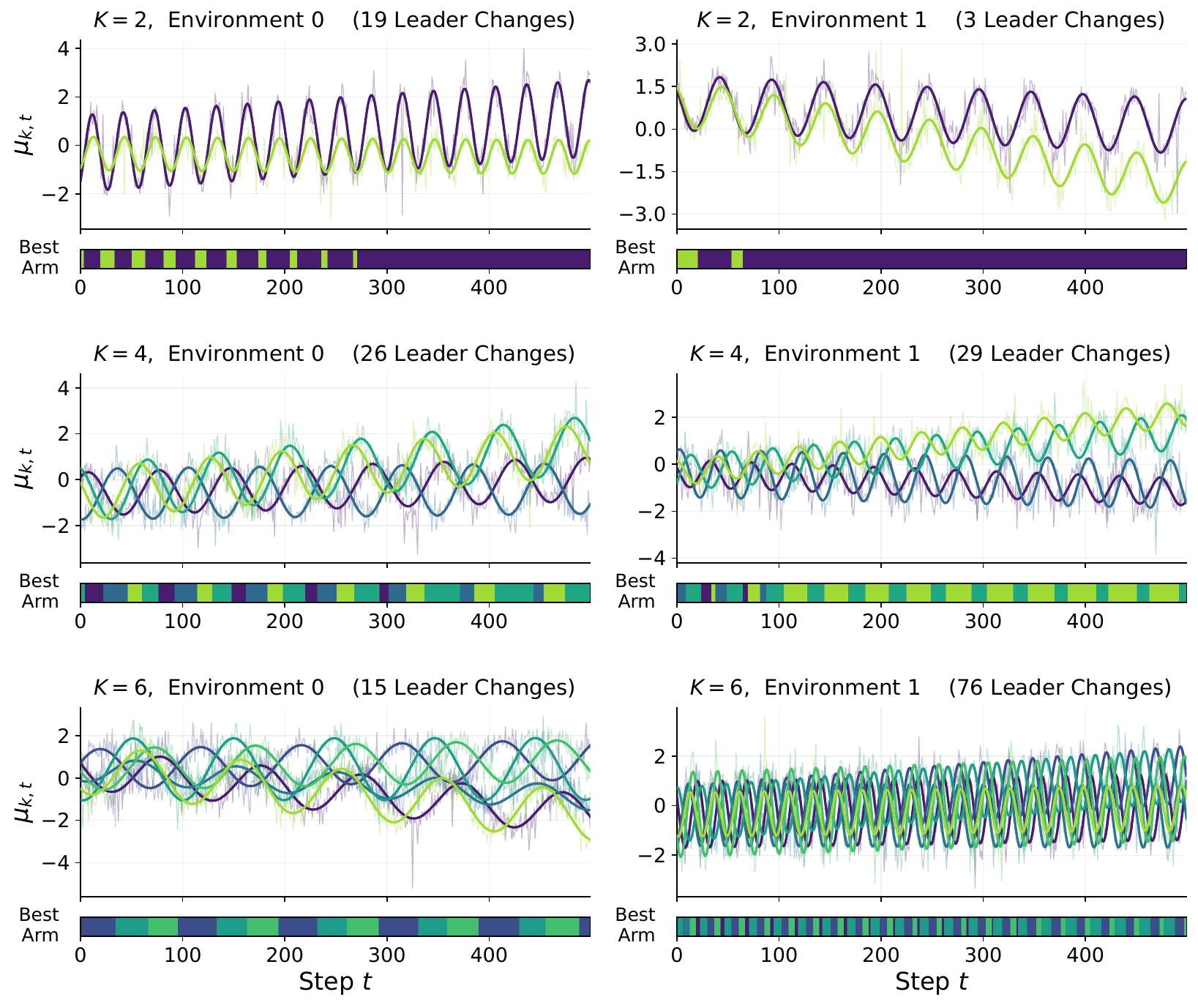}
\caption{\textbf{\code{Seasonal} example environments.} A
shared-period sinusoid with weak per-arm trend. Layout as in Fig.~\ref{fig:env-ARDrift}.}
\label{fig:env-Seasonal}
\end{figure}

\begin{figure}[H]
\centering
\includegraphics[width=0.7\textwidth]{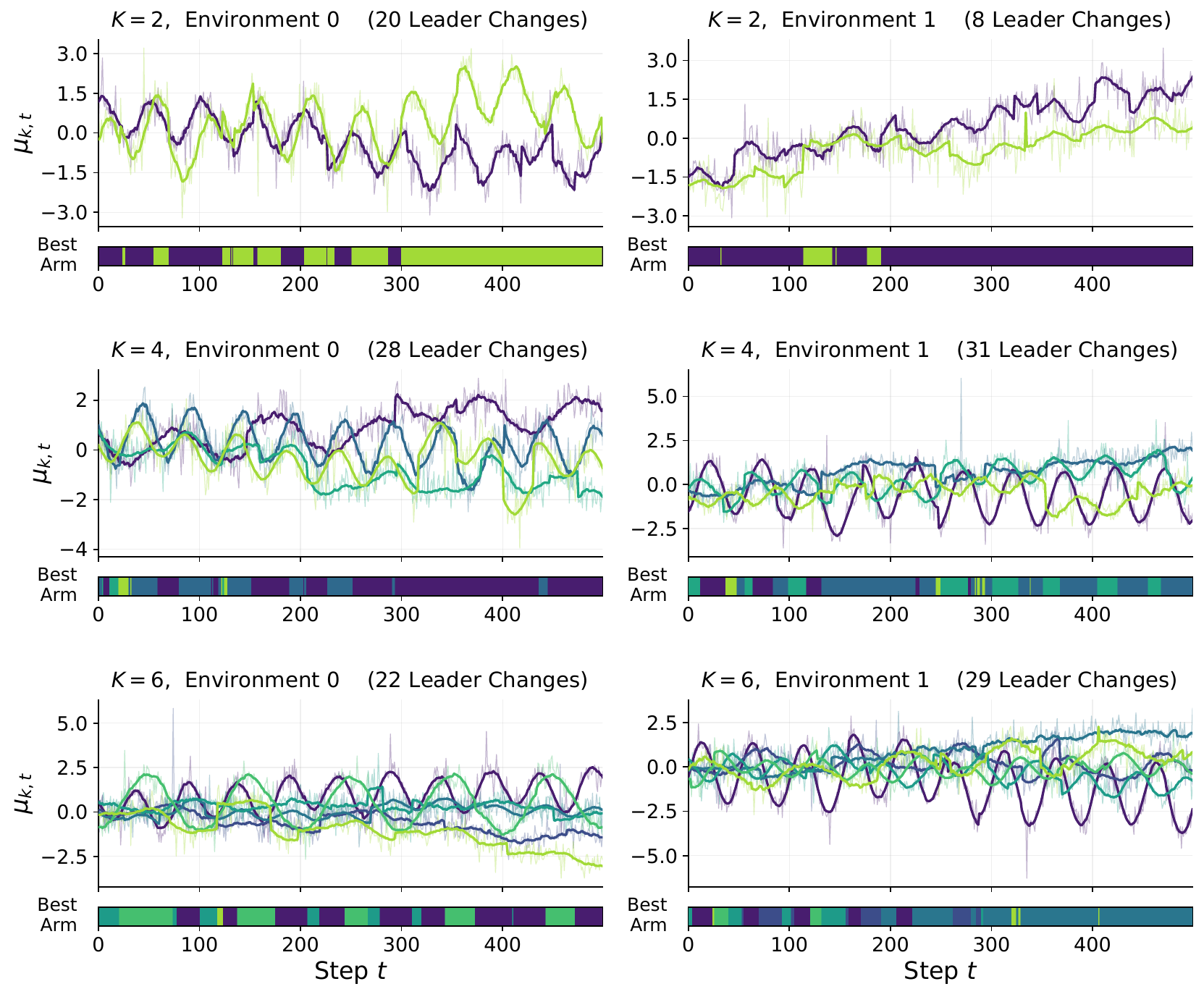}
\caption{\textbf{\code{Mixed} example environments.} Trend, calendar
seasonality, level shifts and an AR(1) residual, every component drawn per arm;
the closest synthetic analogue of a real-data panel. Layout as in
Fig.~\ref{fig:env-ARDrift}.}
\label{fig:env-Mixed}
\end{figure}

\begin{figure}[H]
\centering
\includegraphics[width=0.7\textwidth]{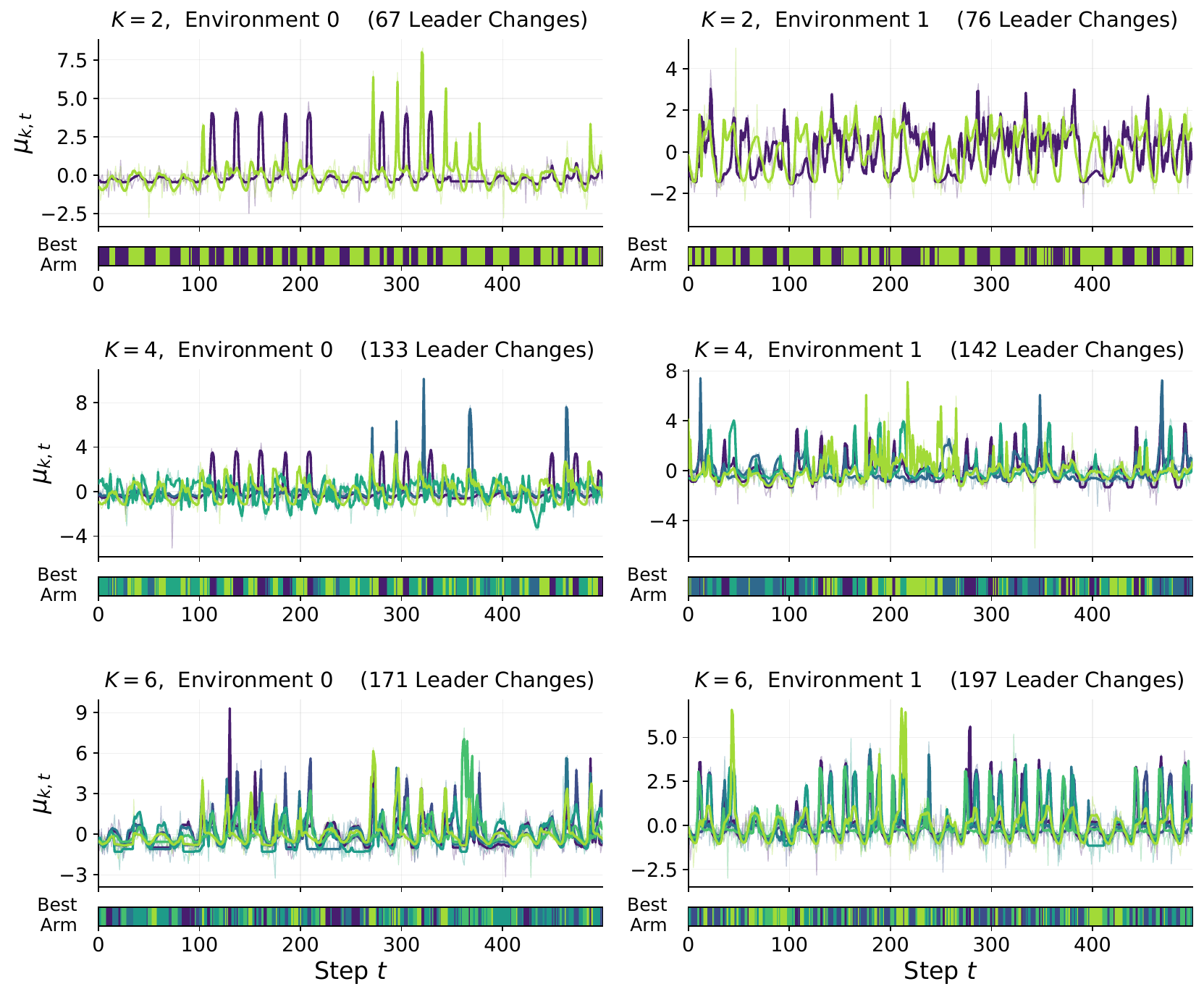}
\caption{\textbf{\code{traffic} example environments.} Columns are two independent
environments of one \code{independent} class; rows are $K = 2, 4, 6$. The latent
mean $\mu[k,t]$ is the per-arm standardised real-data series. Same
synthetic Student-$t$ noise on top, to generate realised rewards $y[k,t]$
(faint), the leading arm $\argmax_k \mu[k,t]$ beneath.}
\label{fig:env-traffic}
\end{figure}

\begin{figure}[H]
\centering
\includegraphics[width=0.7\textwidth]{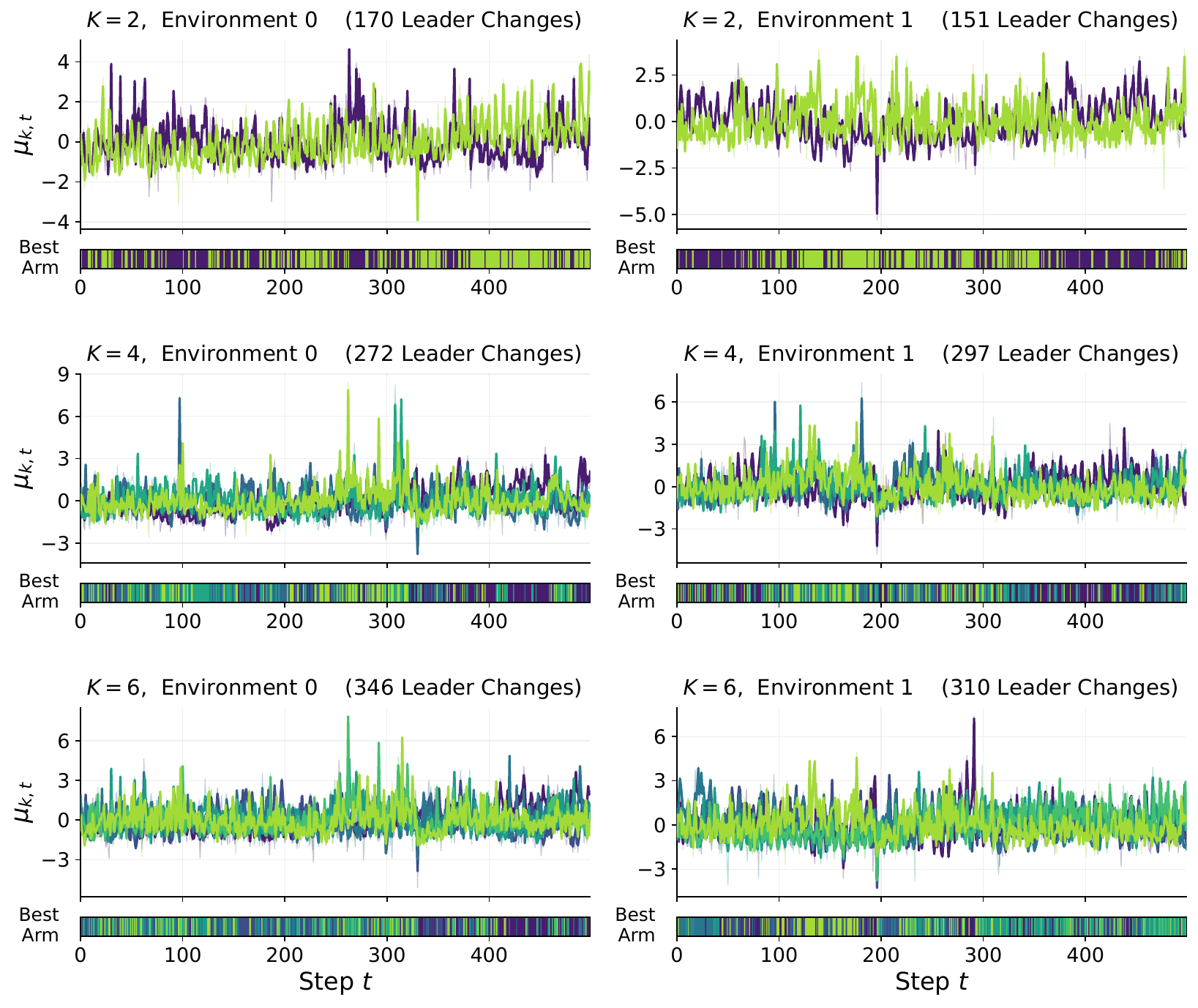}
\caption{\textbf{\code{m5:dept\_store} example environments.} Daily retail
demand at department $\times$ store level. Layout as in
Fig.~\ref{fig:env-traffic}.}
\label{fig:env-m5dept}
\end{figure}

\begin{figure}[H]
\centering
\includegraphics[width=0.7\textwidth]{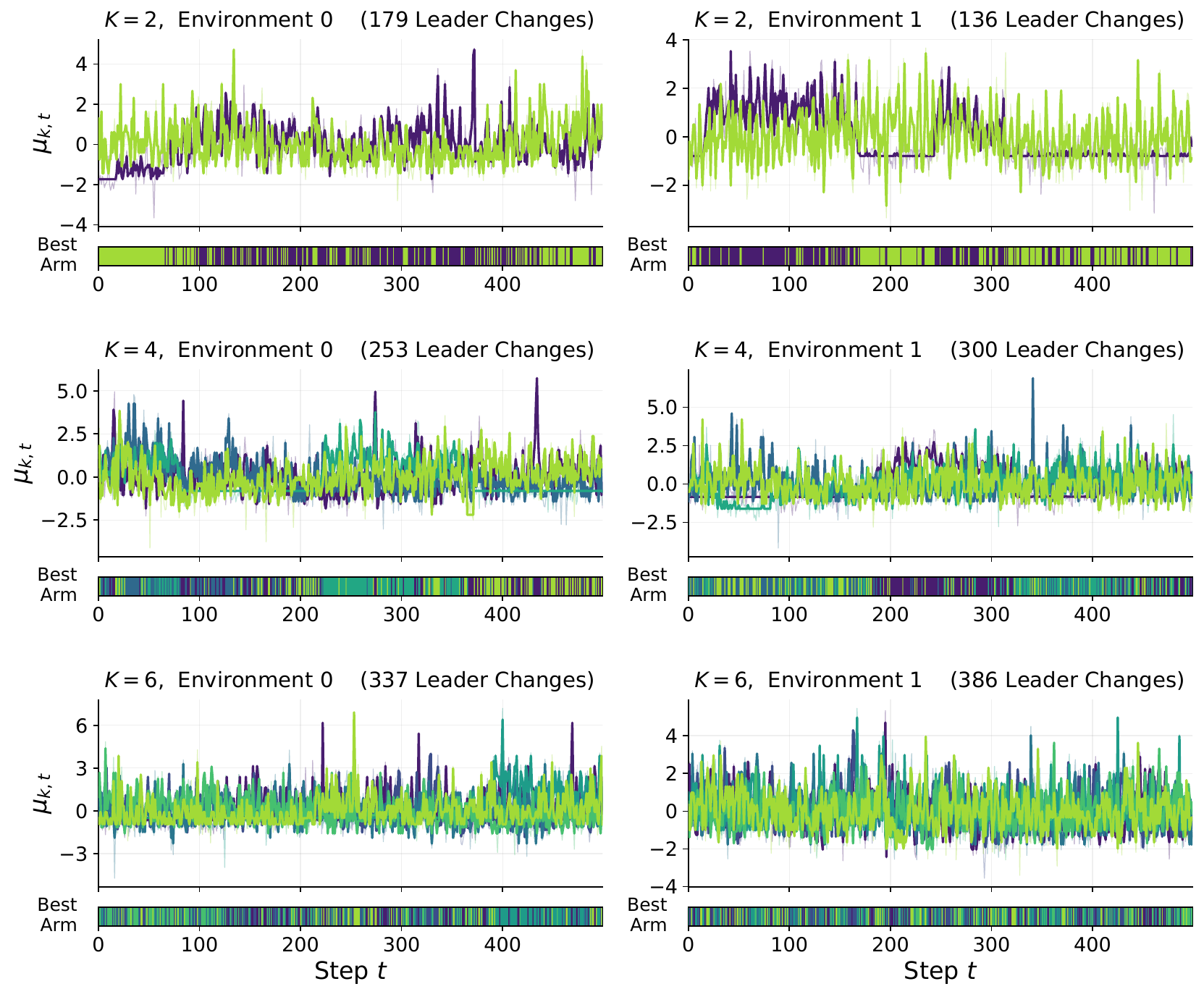}
\caption{\textbf{\code{m5:item} example environments.} Item-level demand summed
over stores, sparser and individually noisier than the department level. Layout
as in Fig.~\ref{fig:env-traffic}.}
\label{fig:env-m5item}
\end{figure}

\begin{figure}[H]
\centering
\includegraphics[width=0.7\textwidth]{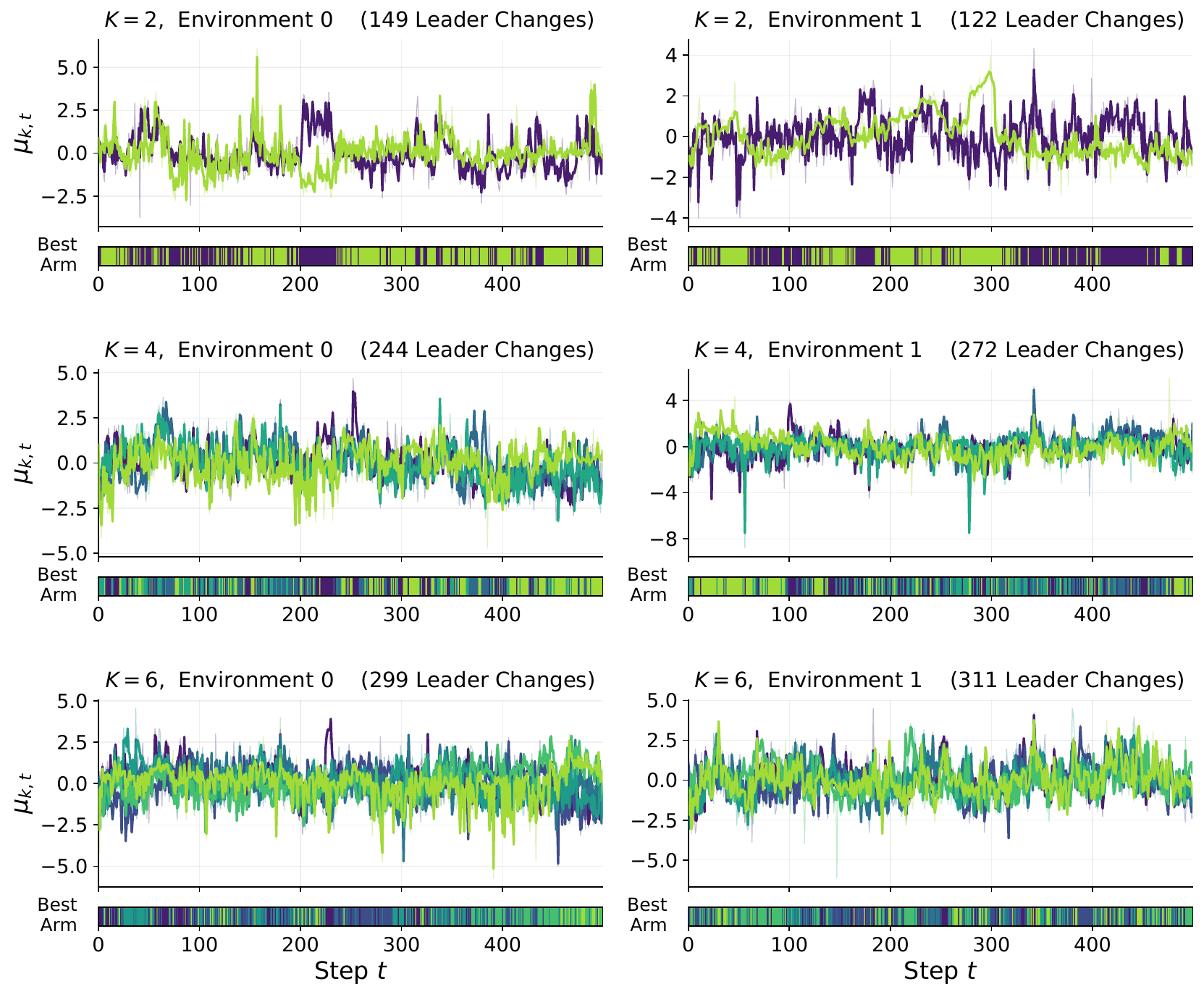}
\caption{\textbf{\code{crypto} example environments.} $15$-minute Binance USDT
log-volume; the panel postdates every backbone's training data. Layout as in
Fig.~\ref{fig:env-traffic}.}
\label{fig:env-crypto}
\end{figure}

Figures~\ref{fig:env-ARDrift}--\ref{fig:env-crypto} show two independent
environments of each synthetic family (\S\ref{app:synthetic}) and each
real-data panel (\S\ref{app:real}) at each arm count. Every panel plots the
latent mean $\mu[k,t]$ over the realised reward stream $y[k,t]$, with the leading arm $\argmax_k \mu[k,t]$ in the strip
beneath.

\clearpage

\section{Compute}
\label{app:compute}

Wall-clock timings on a single Apple M4 Pro. One \emph{run} is one environment
$\times$ one decision rule $\times$ one
bandit seed, i.e.\ $500$ sequential decision steps, each requiring a one-step
forecast for every arm.

\begin{table}[h]
\centering
\caption{Wall-clock cost per run ($T = 500$ steps) by arm count, and total for all $948$ environments.}
\label{tab:compute}
\small
\begin{tabular}{lrrrr}
\toprule
Method & $K=2$ & $K=4$ & $K=6$ & Full grid \\
\midrule
Chronos-2, MV or UV (MPS, batched) & $1.70$ s & $3.43$ s & $5.22$ s & $13.8$ h \\
Chronos-Bolt, ablation (MPS, batched) & $0.32$ s & $0.62$ s & $0.93$ s & $2.5$ h \\
AutoARIMA, native NaN (1 CPU core) & $3.7$ s  & $6.2$ s  & $8.1$ s  & $23.7$ core-h \\
AutoETS, native NaN (1 CPU core)   & $3.4$ s  & $6.1$ s  & $8.0$ s  & $22.7$ core-h \\
\bottomrule
\end{tabular}
\end{table}

Per decision step at $K = 6$ this is roughly $10$ ms for Chronos-2 under
either factorisation, $1.9$ ms for the Chronos-Bolt ablation and $16$ ms for
either classical forecaster. The TSFM figures benefit from cross-run
batching that a single deployed bandit would not enjoy (a single unbatched
Chronos-Bolt call is milliseconds-to-tens-of-milliseconds per step, still well
inside any realistic decision cadence for the motivating applications).

\clearpage

\end{document}